\documentclass[11pt]{article}

\usepackage{amsmath,amsthm}
\RequirePackage[T1]{fontenc}
\RequirePackage[tt=false, type1=true]{libertine}
\RequirePackage[varqu]{zi4}
\RequirePackage[libertine]{newtxmath}

\usepackage[authoryear,round,sort&compress]{natbib}
\usepackage[parfill]{parskip}
\usepackage{microtype}
\usepackage{url}
\usepackage{booktabs}
\usepackage{array}
\usepackage{graphicx}
\usepackage{adjustbox}
\usepackage{multirow}
\usepackage{xcolor}
\usepackage{algorithm}
\usepackage{algpseudocode}
\usepackage[colorlinks=true,linkcolor=blue,citecolor=magenta,urlcolor=red]{hyperref}

\newcommand{\cE}{\mathcal{E}}
\newcommand{\cH}{\mathcal{H}}
\newcommand{\hoff}{h^{L}_{\mathrm{off}}}
\newcommand{\hon}{h^{L}_{\mathrm{on}}}
\newcommand{\vhard}{v_{\mathrm{nudge}}}
\newcommand{\vfull}{v_{\mathrm{naive}}}
\newtheorem{theorem}{Theorem}

\newcommand{\NFit}{500}
\newcommand{\NVal}{150}
\newcommand{\NTest}{300}
\newcommand{\NFitPool}{7{,}473}
\newcommand{\NTestPool}{1{,}319}
\newcommand{\OffTest}{83.0}
\newcommand{\OnTest}{90.7}

\newcommand{\OnTok}{2{,}269}

\newcommand{\OnOverOffTok}{7.0}
\newcommand{\GapTest}{7.7}
\newcommand{\GapTestLo}{+3.7}
\newcommand{\GapTestHi}{+11.7}
\newcommand{\OnCapRate}{3.0}
\newcommand{\OffValAcc}{83.3}

\newcommand{\OffTemp}{0.7}
\newcommand{\OffTopP}{0.8}
\newcommand{\OffTopK}{20}
\newcommand{\OnTemp}{0.6}
\newcommand{\OnTopP}{0.95}
\newcommand{\OnTopK}{20}
\newcommand{\GenSeed}{123}
\newcommand{\CapMatched}{8{,}192}

\newcommand{\NBoot}{10{,}000}
\newcommand{\TokRatioMax}{1.15}
\newcommand{\NSteerRows}{36}
\newcommand{\NNoPick}{6}
\newcommand{\NSteerAll}{42}
\newcommand{\BestSteerAcc}{85.0}

\newcommand{\MeanSteerAcc}{82.8}
\newcommand{\MaxValSteer}{91.3}

\newcommand{\DimGenTest}{84.0}
\newcommand{\DimGenDiff}{+1.0}

\newcommand{\AnsStartTest}{81.7}

\newcommand{\LpSparseTest}{85.0}
\newcommand{\LpSparseDiff}{+2.0}

\newcommand{\RidgeMultiVal}{89.3}

\newcommand{\RidgeMultiDiff}{-4.0}

\newcommand{\NudgeTest}{83.7}
\newcommand{\NudgeDiff}{+0.7}

\newcommand{\NudgeLayer}{11}

\newcommand{\DimGenLayer}{19}
\newcommand{\DimGenStrength}{0.05}

\newcommand{\OracleGenB}{6.7}
\newcommand{\OracleASB}{88.7}

\newcommand{\OracleGenLoopB}{35.3}

\newcommand{\NEasy}{435}
\newcommand{\NHard}{34}

\newcommand{\NHardUsed}{29}

\newcommand{\NStates}{492}
\newcommand{\WEasyUsed}{93.75}
\newcommand{\WHardUsed}{6.25}
\newcommand{\IdentityErr}{9e-15}

\newcommand{\SandTest}{89.7}
\newcommand{\SandDiff}{+6.7}

\newcommand{\SandFire}{19.7}

\newcommand{\SandTokCasc}{1{,}336}
\newcommand{\SandStepsCasc}{1{,}062}

\newcommand{\SandCascOverOn}{59}

\newcommand{\SandStepsCascOverRunOn}{47}

\newcommand{\SandGapClosed}{87}

\newcommand{\MaxRows}{48}

\newcommand{\InterTest}{89.3}

\newcommand{\LookTest}{86.3}

\newcommand{\OmFiveTemp}{1.0}

\newcommand{\SixSandFire}{47.0}

\newcommand{\SixSandTokOverOn}{90}

\newcommand{\SixOffTest}{59.0}
\newcommand{\SixOnTest}{79.0}
\newcommand{\SixGapTest}{20.0}
\newcommand{\SixGapTestLo}{+15.0}
\newcommand{\SixGapTestHi}{+25.0}

\newcommand{\SixOnCapTest}{2.7}

\newcommand{\MhNHead}{213}

\newcommand{\MhCapOn}{16{,}384}
\newcommand{\MhCapOff}{8{,}192}

\newcommand{\MhHSandTokOverOn}{71}

\newcommand{\MhHSandFire}{26.3}

\newcommand{\FwTfItems}{495}
\newcommand{\FwTfPos}{145{,}974}
\newcommand{\FwTfChange}{14{,}775}

\newcommand{\FwTfChangeRate}{10.1}
\newcommand{\FwTfSelChange}{7{,}852}
\newcommand{\FwTfSelLeave}{7{,}852}
\newcommand{\FwTfMaxAnswer}{512}
\newcommand{\FwTfMaxPer}{16}
\newcommand{\FwTfMinLeave}{8}
\newcommand{\FwTfNoDigit}{97.8}
\newcommand{\FwTfWsPunct}{16.0}
\newcommand{\FwOpItems}{492}
\newcommand{\FwOpPos}{136{,}932}
\newcommand{\FwOpFork}{9{,}382}
\newcommand{\FwOpAgree}{125{,}118}
\newcommand{\FwOpForkRate}{6.9}
\newcommand{\FwOpKeptFork}{984}
\newcommand{\FwOpKeptAgree}{2{,}350}
\newcommand{\FwOpTau}{0.5}
\newcommand{\FwOpK}{2}
\newcommand{\FwOpCap}{1{,}024}
\newcommand{\OmtSixClosed}{97.3}
\newcommand{\OmtMcOneOff}{65.0}
\newcommand{\OmtMcOneOn}{83.7}
\newcommand{\OmtMcOneGap}{+18.7}
\newcommand{\OmtMcOneLo}{+13.3}
\newcommand{\OmtMcOneHi}{+24.0}
\newcommand{\OmtMcOneOnCap}{8.0}
\newcommand{\OmtMcOneClosed}{92.0}
\newcommand{\McOffTemp}{0.7}
\newcommand{\McOnTemp}{0.9}
\newcommand{\McTopP}{0.95}

\newcommand{\McOnTok}{2{,}440}

\newcommand{\McSandTest}{82.3}
\newcommand{\McSandDiff}{+17.3}
\newcommand{\McSandLo}{+12.3}
\newcommand{\McSandHi}{+22.3}
\newcommand{\McSandFire}{47.3}
\newcommand{\McSandTok}{2{,}495}
\newcommand{\McSandTokOverOn}{102}
\newcommand{\McSandVal}{90.0}

\newcommand{\OmtMcTwoOff}{92.3}
\newcommand{\OmtMcTwoOn}{92.0}
\newcommand{\OmtMcTwoGap}{-0.3}
\newcommand{\OmtMcTwoLo}{-3.0}
\newcommand{\OmtMcTwoHi}{+2.3}
\newcommand{\OmtMcTwoOnCap}{2.0}
\newcommand{\OmtMcTwoClosed}{97.7}
\newcommand{\OmtFiveTwoOff}{81.0}
\newcommand{\OmtFiveTwoOn}{81.7}
\newcommand{\OmtFiveTwoGap}{+0.7}
\newcommand{\OmtFiveTwoLo}{-4.3}
\newcommand{\OmtFiveTwoHi}{+5.7}
\newcommand{\OmtFiveTwoOnCap}{15.7}
\newcommand{\OmtFiveTwoClosed}{85.7}
\newcommand{\OmtFiveTwoCap}{32{,}768}
\newcommand{\OmtFiveTwoPenOff}{2.0}
\newcommand{\OmtFiveTwoPenOn}{1.5}

\title{Weight-Space Programming Doesn't Replace Thinking, But It Can Decide When to Think: Steerable Activation Nudge Decoding}
\author{John T. Halloran\\ \texttt{halloj3@uw.edu}}
\date{}

\begin{document}
\maketitle

\begin{abstract}
  Hybrid reasoning models, which may either answer directly or reason first, have become widely adopted, allowing a single model to trade inference cost for accuracy on demand.  For such models, reasoning often significantly improves accuracy, yet may cost thousands of additional generated tokens per query.  Recently, weight-space programming (WSP) has been shown to correct reasoning failures of hybrid models by directly editing their weights, without any training.  However, whether WSP may transfer the accuracy of reasoning to a model's non-thinking mode remains unexplored.  To fill this gap, we evaluate \NSteerAll{} WSP configurations--spanning steering vectors and weight edits--and show that none closes the gap between the two modes; for Qwen3-1.7B on GSM8K, the best raises non-thinking accuracy by just 2 points, compared to 8 points for reasoning.  Thus, rather than replace reasoning, we introduce Steerable Activation Nudge Decoding (SAND), a training-free algorithm which decodes two non-thinking drafts, one steered by a \emph{thinking nudge}, and invokes reasoning only when the drafts disagree.  Across three hybrid reasoning models and two benchmarks (GSM8K and MATH-500), we show that SAND closes 87--104\% of the accuracy gap between the two modes, while generating up to 41\% fewer tokens than reasoning.  As these token savings shrink for models with larger thinking gaps, we further introduce QuickSAND, a hardware-aware implementation of SAND for Apple silicon, which runs 1.4 to 2.9 times faster than reasoning across all three models and both benchmarks.

\par\vspace{6pt}\noindent\textbf{Code:} Code and optimizations are available at \url{https://github.com/johnhalloran321/sand-steer}.
\end{abstract}

\section{Introduction}
\label{sec:intro}
  Hybrid reasoning large language models (LLMs) offer the flexibility to answer directly (thinking-off) or first generate an extended reasoning trace (thinking-on).  In practice, however, this flexibility comes at a stark computational trade-off: while thinking-off is typically capable of solving simple tasks, complex tasks often require the significantly longer reasoning traces generated by thinking-on.  For instance, on GSM8K, Qwen3-1.7B's thinking-on mode improves accuracy from \OffTest\% to 90.7\%, yet generates \OnOverOffTok{} times more tokens than thinking-off.  Recently, weight-space programming (WSP)---wherein a targeted activation is shifted via either a direct weight edit or an equivalent steerable activation vector----has demonstrated the ability to correct hybrid models that are prone to looping during reasoning.  Whether WSP can be leveraged to reduce the performance gap between thinking modes---i.e., achieving thinking-on accuracy without full reasoning traces---remains unexplored.

  Herein, we evaluate a large number of linear WSP instances---ranging from \emph{difference-of-means} (DiffMean) steering vectors to linear-program and ridge-regression weight edits---and show that none closes this gap alone; the best raises Qwen3-1.7B's GSM8K test accuracy by just 2 points, compared to the 8 points of thinking-on. To thus close this gap, we introduce \emph{Steerable Activation Nudge Decoding} (SAND), an algorithm which jointly decodes two thinking-off drafts (one of which is steered by a \emph{thinking nudge}), returning their answer if they agree or a speculatively started thinking-on answer otherwise. The thinking nudge is a single vector, added once at the answer-start token,
  and computed without gradients as the DiffMean vector between pairs of thinking-on and thinking-off activations over the same set of questions.
  We show that this nudge vector naturally arises as the term contrasting thinking-off and thinking-on over hard questions, in contrast to the naive DiffMean vector over all questions (which additionally includes thinking-off's activations over easy questions).

We show that SAND is capable of closing nearly all of the \emph{thinking gap}---i.e., thinking-on's accuracy minus thinking-off's---while using far fewer tokens than thinking-on. In particular, Qwen3-1.7B's thinking gaps on GSM8K and
MATH-500 are 7.7 and 12.2 points, respectively, of which SAND closes 87.0\% and 100\%,
while using 41.1\% and 28.8\% fewer tokens.
However, because SAND decodes two thinking-off drafts per question and runs thinking-on whenever they disagree, its token savings shrink as the model's thinking gap grows.  For instance,
the gaps of Qwen3-0.6B and MiniCPM5-1B are more than twice as large than those of Qwen3-1.7B, and SAND thus enables reasoning on roughly half of their questions---compared to just 20\% and 26\% for Qwen3-1.7B.  While SAND still closes
88.3--95.0\% of these larger gaps, it saves only 9.8\% and 13.7\% of thinking-on's tokens for Qwen3-0.6B, and uses 2.3\% more and only  5.8\% fewer for MiniCPM5-1B, respectively.

To thus improve SAND's usability without impacting performance, we introduce QuickSAND, an implementation of the algorithm highly optimized for unified-memory, consumer accelerators.  On Apple silicon, QuickSAND efficiently leverages concurrency of the thinking-off drafts and successive hardware-aware optimizations to significantly lower overall runtimes, particularly for models with high thinking gaps.  Averaged over Qwen3-0.6B and MiniCPM5-1B---the models with the highest thinking gaps and thus the least overall SAND token savings---runs, QuickSAND reduces GSM8K runtimes by 52\% and 57\% compared to full thinking-on and SAND, respectively, and 33\% and 23\% on MATH-500.  For Qwen3-1.7B, whose low thinking gap directly allowed significant SAND token savings, QuickSAND further speeds up necessary reasoning: QuickSAND reduces GSM8K runtimes by 60\% and 9\% compared to full thinking-on and SAND, respectively, and 66\% and 41\% on MATH-500.

We summarize our main contributions as follows:
\begin{itemize}
\item We show that the evaluated WSP instances do not the thinking gap alone on GSM8K: for Qwen3-1.7B, the best reaches \BestSteerAcc\% test accuracy, compared to 90.7\% for thinking-on (agentic editor search was not tested).
\item We derive the thinking nudge vector, and show that its DiffMean decomposes into contrastive terms for thinking-off over all question difficulties and both thinking modes over hard questions (Theorem~\ref{thm:split}).
\item We introduce SAND, which closes 87--104\% of the thinking gap across three models on GSM8K and MATH-500, with the nudge fit on GSM8K alone.  We show that SAND is capable of achieving this while generating up to 41\% fewer tokens than thinking-on, for low-thinking-gap model.
\item We introduce QuickSAND, an implementation of SAND optimized for common consumer accelerators, which runs 1.4--2.9 times faster than full thinking-on across all three models and both tasks.
\end{itemize}

\section{Weight-space programming and activation steering}
\label{sec:background}
WSP has recently emerged as a promising alternative to fine-tuning, wherein a frontier LLM reads and writes a network's weights directly, without
gradients~\citep{takehi2026weightspace}.  In~\citet{takehi2026weightspace}, GPT-6 Astra edited the open-source weights of Qwen3.5-0.8B, removing a single direction written to by two MLPs.  The edit reduced Qwen3.5-0.8B's high loop rates with thinking-on, thus raising MATH-500 accuracy from 7.9\% to 48.1\% in this thinking mode. However, it is worth pointing out that this \emph{Astra edit} reduced the share of answers which hit the token cap from 93\% to 33\%, leaving further room for improvement.  Subsequently, \citet{wang2026closerlook} generally showed that the Astra Edit is equivalent to a special case of \emph{activation steering}~\citep{hsu2026clas}.  Additionally, \citet{barry2026wslp} showed that the Astra edit may be rebuilt using a linear program, and that a plain steering vector matches its accuracy.  We thus equivalently refer to WSP as activation steering, and use both terms interchangeably.  When the context is clear, we will also refer to either as steering.

Activation steering has been used extensively across diverse tasks, e.g., to mediate refusal~\citep{arditi2024refusal,lee2025cast}, improve truthfulness~\citep{li2023iti,zou2023repe}, and induce reasoning behaviors~\citep{venhoff2025base,wu2026jacobian}.  In order to control LLM behavior, steering adds a vector to a given model's hidden states during the forward pass, either constant or a linear function of the model's activations.  For the latter, the addition may be equivalently written as a weight edit.  Herein, we evaluate \NSteerAll{} WSP instances, grouped as in Table~\ref{tab:steerfull} into steering vectors and weight edits.

The steering vectors comprise \emph{constant vectors}, i.e., single-layer DiffMean~\citep{panickssery2023caa} between thinking-on and thinking-off activations, directions learned by gradient
descent~\citep{wollschlager2025geometry}, and vectors at multiple layers steered jointly~\citep{zou2023repe}.
The weight edits comprise rank-one edits of an MLP output solved by linear programming (LP)~\citep{barry2026wslp}, multi-parameter edits solved in closed form by ridge regression~\citep{meng2022memit}, and
LP edits additionally applied instead to attention output and value projections.  Constant vectors are applied at every generated token, at the answer-start token only, or over a fading window, while weight edits are applied at every token or at the answer-start token only.

Unlike DiffMean, which require only the states at the answer-start token, weight edits and directions learned by gradient descent must be told at which answer positions thinking-off should change and at which it
should be left alone; as the two thinking modes write different answers, these labels are supplied by either \emph{teacher forcing}~\citep{williams1989teacherforcing}, which forces thinking-on's answer through
thinking-off, or \emph{on-policy fitting}~\citep{ross2011dagger}, which labels thinking-off's own answers with thinking-on.
Table~\ref{tab:frameworks} maps every group to its fitting framework and application site.

\begin{table}[!htbp]
\centering
\caption{Fitting Framework, Target, and Site of Each Evaluated WSP Instance (Qwen3-1.7B): ``TF'' and ``OP'' denote teacher forcing and on-policy fitting (Appendix~\ref{sec:frameworks}), ``neither'' a fit without position labels, and ``OP / TF'' one row for each. The last column lists the edited site and the layers searched, indexed from 0 (layer 27 is the last); MLP denotes a layer's MLP output projection.}
\label{tab:frameworks}
\footnotesize\setlength{\tabcolsep}{4pt}\renewcommand{\arraystretch}{0.88}
\begin{tabular}{@{}>{\raggedright\arraybackslash}p{0.41\linewidth}>{\raggedright\arraybackslash}p{0.17\linewidth}>{\raggedright\arraybackslash}p{0.12\linewidth}>{\raggedright\arraybackslash}p{0.24\linewidth}@{}}
\toprule
Evaluated WSP & Framework & Target & Site; layers \\
\midrule
\multicolumn{4}{@{}l}{\textbf{Steering vectors}} \\
\multicolumn{4}{@{}l}{\quad\emph{Single-layer DiffMean}} \\
\hangindent=2em\hspace{2em}DiffMean, every generated token & neither & -- & residual; 7, 11, 15, 19 \\
\hangindent=2em\hspace{2em}DiffMean, answer-start token only & neither & -- & residual; 7, 11, 15 \\
\hangindent=2em\hspace{2em}DiffMean, fading window & neither & -- & residual; 11, 15 \\
\hangindent=2em\hspace{2em}DiffMean, position-weighted & neither; weights from TF & -- & residual; 11, 15 \\
\hangindent=2em\hspace{2em}DiffMean over change positions & TF & mean shift on $\mathcal{C}$ & residual; 27 \\
\hangindent=2em\hspace{2em}DiffMean at the J-lens-selected layer & neither; layer ranked on $\mathcal{C}$ & -- & residual; 24 (selected) \\
\hangindent=2em\hspace{2em}$\vfull$ and $\vhard$, answer-start token only & neither & -- & residual; 11, 15, 19 \\
\multicolumn{4}{@{}l}{\quad\emph{Directions learned by gradient descent}} \\
\hangindent=2em\hspace{2em}Learned direction & TF & token & residual; 27 \\
\hangindent=2em\hspace{2em}Learned per-layer directions & TF & token & residual; 7/11/15 or 9/18/27 \\
\multicolumn{4}{@{}l}{\quad\emph{Multiple layers steered jointly}} \\
\hangindent=2em\hspace{2em}Three best or equidistant layers, strengths scaled or by coordinate ascent on validation accuracy & neither & -- & residual; 7/11/15 or 9/18/27 \\
\hangindent=2em\hspace{2em}Three best layers, strengths by coordinate ascent on a teacher-forced score & neither; strengths by TF & -- & residual; 7/11/15 \\
\midrule
\multicolumn{4}{@{}l}{\textbf{Weight edits}} \\
\multicolumn{4}{@{}l}{\quad\emph{Rank-one LP edits of an MLP output matrix}} \\
\hangindent=2em\hspace{2em}LP edit, last layer & TF & displacement & MLP; 27 \\
\hangindent=2em\hspace{2em}LP edit, layer $\times$ strength search & TF & displacement & MLP; 7, 11, 15, 19 \\
\hangindent=2em\hspace{2em}J-lens-linearized LP edit & TF & margin & MLP; 22, 23, 24 \\
\hangindent=2em\hspace{2em}Joint J-lens-linearized LP edit & OP / TF & margin & MLP; 12 layers in 10--24, or 22--24 \\
\hangindent=2em\hspace{2em}LP edits, answer-start token only (reused, no refit) & OP / TF & as fitted & as fitted; answer-start token only \\
\multicolumn{4}{@{}l}{\quad\emph{Ridge-regression edits}} \\
\hangindent=2em\hspace{2em}Ridge edit, last layer & TF & margin & MLP or residual map; 27 \\
\hangindent=2em\hspace{2em}Ridge edit, last layer, on-policy or with matched settings & OP / TF & margin & MLP; 27 \\
\hangindent=2em\hspace{2em}Ridge edit, layers 7/11/15/19 & TF & state & MLP or residual map \\
\hangindent=2em\hspace{2em}Ridge edit, all 28 layers & TF & state & MLP (with or without attention output) or residual map \\
\hangindent=2em\hspace{2em}Ridge edits, answer-start token only (reused, no refit) & OP / TF & as fitted & 27; answer-start token only \\
\multicolumn{4}{@{}l}{\quad\emph{LP edits at attention sites}} \\
\hangindent=2em\hspace{2em}Joint J-lens-linearized LP edit, attention output projection & OP / TF & margin & attention output; 22--24 \\
\hangindent=2em\hspace{2em}Joint J-lens-linearized LP edit, attention value projection & OP / TF & margin & attention value; 12 layers in 10--24 \\
\bottomrule
\end{tabular}
\end{table}

\subsection{The Thinking Gap for Hybrid Reasoning Models}
Chain-of-thought reasoning~\citep{wei2022chain} has become a cornerstone of highly capable LLMs across diverse modalities.
However, reasoning traces can be costly, e.g., Qwen3-1.7B generates an average of 2{,}269 thinking-on tokens per GSM8K question and 3{,}955 per MATH-500 question (Section~\ref{sec:results}), with the length of
the trace growing with task difficulty~\citep{su2025between}.
To address this trade-off, hybrid reasoning models are trained to support both quick, direct answers with thinking-off and extended reasoning traces with thinking-on, wherein the mode is selected by the user at
inference time~\citep{yang2025qwen3}.  In practice, however, this choice is made per deployment rather than per query: thinking-off answers most questions correctly at a fraction of the cost, yet thinking-on remains necessary for the questions thinking-off gets wrong, and the thinking gap between the two modes is thus either paid for in tokens or lost in accuracy.

Further compounding the inference-time choice between thinking modes, thinking-off also remains highly capable on reasoning tasks~\cite{ma2025nothinking}, with the thinking gap varying widely across models (Table~\ref{tab:othermodels}).  Herein, we determine whether WSP instances can bridge this gap.  We choose three hybrid models whose thinking modes display a significant difference in performance: Qwen3-1.7B, Qwen3-0.6B, and MiniCPM5-1B.

\begin{table*}[!htbp]
\centering\small\setlength{\tabcolsep}{4pt}
\caption{The Thinking Gap of Hybrid Models on GSM8K: ``Off'' and ``On'' are thinking-off and thinking-on test accuracies (\%), and ``Gap'' is their paired difference in points. ``Significant gap'' marks a gap whose 95\% interval (Table~\ref{tab:othermodelsci}) excludes zero; SAND is evaluated on these models. ``Cap hits'' and ``Closed'' are the percentages of thinking-on generations which hit the token cap and which close their thinking block, respectively.}
\label{tab:othermodels}
\begin{tabular}{lrrrcrr}
\toprule
& \multicolumn{2}{c}{Test Acc} & & & & \\
\cmidrule(lr){2-3}
Model & Off & On & Gap & Significant gap & Cap hits & Closed \\
\midrule
Qwen3-1.7B & \OffTest & \OnTest & $+\GapTest$ & \textcolor{green!60!black}{\checkmark} & \OnCapRate & 99.7 \\
Qwen3-0.6B & \SixOffTest & \SixOnTest & $+\SixGapTest$ & \textcolor{green!60!black}{\checkmark} & \SixOnCapTest & \OmtSixClosed \\
MiniCPM5-1B & \OmtMcOneOff & \OmtMcOneOn & $\OmtMcOneGap$ & \textcolor{green!60!black}{\checkmark} & \OmtMcOneOnCap & \OmtMcOneClosed \\
MiniCPM5-2B & \OmtMcTwoOff & \OmtMcTwoOn & $\OmtMcTwoGap$ & \textcolor{red}{$\times$} & \OmtMcTwoOnCap & \OmtMcTwoClosed \\
Qwen3.5-0.8B & 56.0 & 15.7 & $-40.3$ & \textcolor{red}{$\times$} & 83.3 & 16.7 \\
Qwen3.5-2B & \OmtFiveTwoOff & \OmtFiveTwoOn & $\OmtFiveTwoGap$ & \textcolor{red}{$\times$} & \OmtFiveTwoOnCap & \OmtFiveTwoClosed \\
Gemma-4-E2B & 90.0 & 90.3 & $+0.3$ & \textcolor{red}{$\times$} & 0.0 & 100.0 \\
\bottomrule
\end{tabular}
\end{table*}

\section{Methods}
\subsection{The Thinking Nudge: Steering Thinking-Off Towards Reasoning}
\label{sec:nudge}
Consider Qwen3-1.7B in Table~\ref{tab:othermodels}, whose thinking-off mode answers \OffTest\% of the GSM8K test questions correctly, compared to 90.7\% for thinking-on.
Thinking thus matters for only a small set of questions: of the \NFit{} GSM8K training questions used to fit WSP instances, both Qwen3-1.7B modes answer \NEasy{} correctly, whereas only \NHard{} are answered correctly by thinking-on alone.  A steering vector should thus preserve thinking-off's answers on the former, while moving only the latter.
We now show that the naive DiffMean vector over these questions, which subtracts the mean activation of wrong answers from that of correct answers, decomposes into two terms: a term which contrasts easy and hard
  questions under thinking-off alone (and, thus, does not reflect thinking), and a term which contrasts thinking-off and thinking-on over the hard questions only (we take as the thinking nudge).

Let $h^{L}_{t}(x) \in \mathbb{R}^{d}$ denote an LLM's residual-stream state at the output of decoder layer $L$, for an input sequence $x$ and position $t$.
Given a steering vector $v \in \mathbb{R}^{d}$ and a set of positions $\mathcal{T}$, activation steering adds $v$ to this state during the forward pass, i.e.,
\begin{equation}
h^{L}_{t} \leftarrow h^{L}_{t} + \alpha\, v, \qquad t \in \mathcal{T},
\label{eq:steer}
\end{equation}
where $\alpha \geq 0$ is the steering strength~\citep{turner2023actadd,panickssery2023caa}; all later layers (and all later positions through, attention), read this shifted state.
The simplest steering vector is the DiffMean between a set of inputs $\mathcal{D}^{+}$ (which displays a target behavior) and a set $\mathcal{D}^{-}$ (which does not):
\begin{equation}
v = \frac{1}{|\mathcal{D}^{+}|} \sum_{x \in \mathcal{D}^{+}} h^{L}_{t(x)}(x) - \frac{1}{|\mathcal{D}^{-}|} \sum_{x \in \mathcal{D}^{-}} h^{L}_{t(x)}(x),
\label{eq:dim}
\end{equation}
where $t(x)$ is a designated read position, e.g., the last token~\citep{panickssery2023caa,arditi2024refusal}.
Herein, both sets are built from the two thinking modes of a single model.

For a question $q$, let $x_{\mathrm{off}}(q)$ be the thinking-off prompt---which ends with the chat template's closed, empty thinking block---and let $x_{\mathrm{on}}(q)$ be the thinking-on prompt followed by the model's own reasoning trace and its closing tag.
Both sequences thus end at the \emph{answer-start} token, i.e., the token after which the answer follows.
We write $\hoff(q)$ and $\hon(q)$ for the layer-$L$ states at the answer-start token of $x_{\mathrm{off}}(q)$ and $x_{\mathrm{on}}(q)$, respectively, and $d^{L}(q) = \hon(q) - \hoff(q)$ for the per-question thinking shift.

Let $\cE$ be the (easy) set of fit questions which both modes answer correctly and let $\cH$ be the (hard) set which only thinking-on answers correctly.  Note that the latter implies reasoning is required for the given model to solve such hard questions.
Let $y_{\mathrm{off}}(q)$ and $y_{\mathrm{on}}(q)$ denote the answers of thinking-off and thinking-on, respectively.
Consider the sets
\begin{equation}
\mathcal{D}^{+} = \{ x_{\mathrm{off}}(q) \oplus y_{\mathrm{off}}(q) : q \in \cE \} \cup \{ x_{\mathrm{on}}(q) \oplus y_{\mathrm{on}}(q) : q \in \cH \}, \qquad
\mathcal{D}^{-} = \{ x_{\mathrm{off}}(q) \oplus y_{\mathrm{off}}(q) : q \in \cH \},
\label{eq:sets}
\end{equation}
where $\oplus$ denotes concatenation.
$\mathcal{D}^{+}$ are the answers we wish to produce--thinking-off's where it is right, thinking-on's where thinking is needed--and $\mathcal{D}^{-}$ are the answers where thinking-off was wrong.

Applying Equation~\ref{eq:dim} to $\mathcal{D}^{+}$ and $\mathcal{D}^{-}$ at the answer-start token $t_{a}$ of each sequence yields the following DiffMean vector:
\begin{align}
  \vfull &= \frac{1}{|\cE| + |\cH|} \Big( \sum_{q \in \cE} h^{L}_{t_{a}}\big(x_{\mathrm{off}}(q) \oplus y_{\mathrm{off}}(q)\big) + \sum_{q \in \cH} h^{L}_{t_{a}}\big(x_{\mathrm{on}}(q) \oplus
  y_{\mathrm{on}}(q)\big) \Big) \nonumber \\
  &\qquad - \frac{1}{|\cH|} \sum_{q \in \cH} h^{L}_{t_{a}}\big(x_{\mathrm{off}}(q) \oplus y_{\mathrm{off}}(q)\big) \nonumber \\
  &= \frac{1}{|\cE| + |\cH|} \Big( \sum_{q \in \cE} \hoff(q) + \sum_{q \in \cH} \hon(q) \Big) - \frac{1}{|\cH|} \sum_{q \in \cH} \hoff(q),
  \label{eq:vfull}
\end{align}
where the second equality holds under causal attention, as each answer follows $t_{a}$ and thus does not enter its state.

We thus have the following:
\begin{theorem}
\label{thm:split}\label{prop:split}
Let $\mu_{\cE}$ and $\mu_{\cH}$ be the means of $\hoff(q)$ over $\cE$ and $\cH$, respectively. Then
\begin{equation}
\vfull = \frac{|\cE|}{|\cE| + |\cH|} \big( \mu_{\cE} - \mu_{\cH} \big) + \frac{|\cH|}{|\cE| + |\cH|}\, \vhard, \qquad \vhard = \frac{1}{|\cH|} \sum_{q \in \cH} \big( \hon(q) - \hoff(q) \big).
\label{eq:vhard}
\end{equation}
\end{theorem}
The proof of Theorem~\ref{thm:split} is available in Appendix~\ref{app:split}.
The DiffMean vector over $\mathcal{D}^{+}$ and $\mathcal{D}^{+}$ thus splits into into two contrastive terms.  The first, $\mu_{\cE} - \mu_{\cH}$, compares thinking-off's states on easy questions with its states on hard questions; as both sides are thinking-off, this term does not reflect reasoning.
The second, $\vhard$, compares thinking-on with thinking-off on each hard question, and thus isolates the shift caused by thinking.
We thus define the thinking nudge as $\vhard$ of Equation~\ref{eq:vhard}, added once at the answer-start token.

\paragraph{Why only the answer-start token.}
Adding each question's own shift $d^{L}(q)$ at every generated token is destructive: at layer 11, GMSK8K validation accuracy under Qwen3-1.7B collapses to \OracleGenB\% with \OracleGenLoopB\% of generations entering repetition loops.
In stark contrast, the same per-question shift added only at the answer-start token yields \OracleASB\% (thinking-off: \OffValAcc\%).
Added at a single token, the per-question shift thus does not break generation, yet still influences the entire answer.

\subsection{Steerable Activation Nudge Decoding}
\label{sec:sand}

\begin{figure}[!htbp]
\centering
\includegraphics[width=\linewidth]{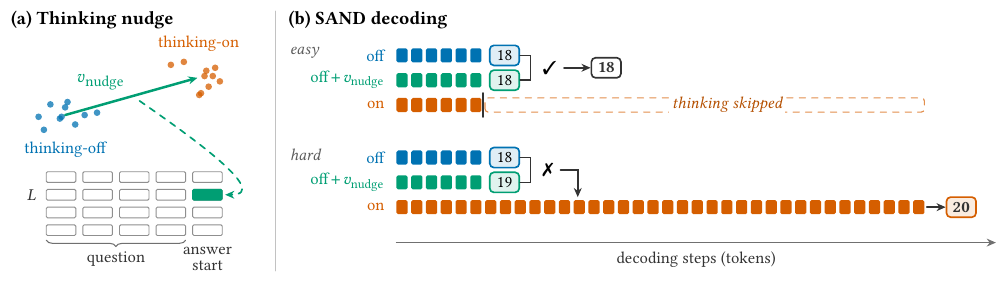}
\caption{SAND thinks only when a plain and a nudged draft disagree: (a) The thinking nudge $\vhard$ is the mean shift from thinking-off to thinking-on activations over hard questions, and is added once at layer $L$ of the answer-start token; points are illustrative, not data. (b) SAND decodes a plain and a nudged thinking-off draft alongside a speculatively started thinking-on row. If the drafts agree (easy), thinking-on is stopped and their answer is returned; if they disagree (hard), thinking-on runs to completion and its answer is returned.  The nudged draft may alternatively be replaced by any WSP instance.}
\label{fig:sand}
\end{figure}

Rather than use the nudge to wholly replace thinking, SAND uses it to decide when thinking is needed.
Intuitively, the nudge should preserve thinking-off's answers where thinking-off is already right, while moving its answers where thinking is needed; disagreement between a plain and a nudged thinking-off draft thus flags the questions which require thinking.
SAND thus decodes three rows for each question: a thinking-off row, a nudged thinking-off row (i.e., with $\vhard$ added at the answer-start token), and a thinking-on row.
The two thinking-off rows share one prompt prefill, since the nudge only touches the final prompt column, while the thinking-on row is started speculatively from its own template and stopped as soon as the two drafts agree.
SAND is illustrated in Figure~\ref{fig:sand} and detailed in Algorithm~\ref{alg:sand}.

\begin{algorithm}[!htbp]
\caption{Steerable Activation Nudge Decoding (SAND), live early-stop setting}
\label{alg:sand}
\begin{algorithmic}[1]
\Require question $q$; model $\pi_\theta$; nudge $\vhard$ at layer $L$; answer extractor $\mathrm{ans}(\cdot)$, with $\mathrm{ans}(r) = \bot$ if row $r$ yields no extractable answer
\State Prefill $x_{\mathrm{off}}(q)$ once; fork the cache into rows $r_{\mathrm{off}}$ and $r_{\mathrm{nud}}$
\State Prefill the thinking-on prompt of $q$ into row $r_{\mathrm{on}}$ \Comment{speculative}
\State At the answer-start token of $r_{\mathrm{nud}}$ only: $h^{L} \leftarrow h^{L} + \vhard$
\While{$r_{\mathrm{off}}$ or $r_{\mathrm{nud}}$ is unfinished}
  \State Decode one token for every unfinished row (lockstep)
\EndWhile
\If{$\mathrm{ans}(r_{\mathrm{off}}) = \mathrm{ans}(r_{\mathrm{nud}}) \neq \bot$}
  \State Stop $r_{\mathrm{on}}$; \Return $\mathrm{ans}(r_{\mathrm{off}})$ \Comment{agreement: thinking is not needed}
\Else
  \State Decode $r_{\mathrm{on}}$ to completion; \Return $\mathrm{ans}(r_{\mathrm{on}})$ \Comment{disagreement or $\bot$: think}
\EndIf
\end{algorithmic}
\end{algorithm}

Compared to alternative approaches, we note that:
\begin{itemize}
\item Steering and weight editing methods apply one intervention to every question. In contrast, SAND applies thinking only where two cheap drafts disagree.
\item No training, labels, or changes to model weights are required at inference time; the nudge is a closed-form mean over \NHard{} fit questions.
\item SAND subsumes both modes; if the drafts always agree, SAND defaults to thinking-off, and if they never agree, SAND defaults to thinking-on.
\end{itemize}

Furthermore, SAND's cost depends on how often its non-reasoning drafts agree.
We refer to the percentage of questions on which the drafts disagree (i.e., those answered by thinking-on) as the \emph{fire rate}.
For batched evaluation, we run SAND as a cascade, wherein both drafts are first decoded for every question, and thinking-on is decoded only upon disagreement.
The cascade returns the same answers as Algorithm~\ref{alg:sand}, and is detailed in Appendix~\ref{app:sandcasc}.

\subsection{QuickSAND}
\label{sec:quicksand}
We now detail how QuickSAND reduces the wall-clock time of SAND without degrading its decisions.
Both forms of SAND (Algorithms~\ref{alg:sand} and~\ref{alg:sandcasc}) decode short thinking-off drafts alongside long thinking-on traces.
Under a fixed memory limit, their wall-clock time thus depends on how efficiently such rows of different lengths are decoded together.
On Apple silicon, mlx-vlm\footnote{\url{https://github.com/Neywa-Labs/mlx-vlm}} pads the key-value (KV) cache of every row to the longest row of the batch.
Paged attention is available through vLLM Metal,\footnote{\url{https://github.com/vllm-project/vllm-metal}} yet it does not provide an interface to steer a single row at a single token, as SAND's nudged draft
requires.

QuickSAND's paged engine was thus built within MLX~\citep{mlx2023}, following PagedAttention~\citep{kwon2023pagedattention}.
For Algorithm~\ref{alg:sand}, the KV cache of each row is stored in fixed-size blocks of a preallocated pool, and decode attention is computed by a paged Metal kernel.
The two drafts share the blocks of their single prefilled prompt, so that stopping thinking-on upon draft agreement directly frees their blocks.
For Algorithm~\ref{alg:sandcasc}, which batches many questions, the engine additionally bounds prompt prefills, re-admits paused rows in chunks, and admits questions in order of decreasing prompt length.
All eight optimizations are detailed in Appendix~\ref{app:quicksand}.
QuickSAND is thus equivalent to SAND up to near-ties, since batch shapes and reduction order change.

\section{Results}
\label{sec:results}

\paragraph{Experimental details.}
WSP instances were evaluated on Qwen3-1.7B using GSM8K~\citep{cobbe2021gsm8k}.
\NFit{} fit and \NVal{} validation questions were sampled from its training pool, and \NTest{} test questions from its test pool.
Of the \NFit{} fit questions, only \NHard{} are hard (i.e., answered correctly by thinking-on alone), which the thinking nudge is subsequently fit over.
SAND was evaluated on the three hybrid reasoning models whose GSM8K thinking gap is significant (Table~\ref{tab:othermodels}), i.e., Qwen3-1.7B~\citep{yang2025qwen3}, Qwen3-0.6B, and MiniCPM5-1B.
SAND was further evaluated on \MhNHead{} level 1--4 questions sampled from MATH-500~\citep{lightman2023verify}.
To demonstrate generalization, each model's GSM8K nudge vector was directly used for MATH-500 testing (nothing was fit or selected on MATH-500).

All hyperparameters (layer, strength, positions, and method-specific settings) were selected on the GSM8K validation split by a \emph{selection gate}.
A configuration is eligible if its mean number of generated tokens is at most \TokRatioMax{} times that of thinking-off, and its rates of repetition loops and token-cap hits do not exceed those of thinking-off.
The eligible configuration with the highest validation accuracy is selected only if it \emph{strictly} beats thinking-off; otherwise, no intervention is selected.
Each selected configuration was then evaluated once on the test split.

Differences between methods were calculated per question.
All experiments were run on an Apple M2 Pro with 16GB of memory using MLX.
Further experimental details (sampling settings, token caps, and grading) are available in Appendix~\ref{sec:setup}.

\subsection{Weight-space programming does not close the gap alone}

\begin{table*}[!htbp]
\centering\small
\caption{Test Accuracy of Scripted WSP Instances on GSM8K (Qwen3-1.7B): Each row is the configuration chosen by the selection gate and evaluated once on the \NTest{} test questions; ``Val Acc'' is thus selection-biased. ``Tokens'' are mean generated tokens relative to thinking-off, and $\Delta$ is the paired difference to thinking-off in points. A representative subset of rows is shown; all \NSteerRows{} configurations are listed in Table~\ref{tab:steerfull}, and row labels are defined in Appendix~\ref{sec:methods}. Bold marks the best value per column among the WSP instances.}
\label{tab:steer}
\begin{adjustbox}{max width=\linewidth}
\begin{tabular}{@{}lcccc@{}}
\toprule
Method & Val Acc & Test Acc & Tokens ($\times$ off) & $\Delta$ [95\% CI] \\
\midrule
Thinking-off & 83.3 & 83.0 & 1.00 & -- \\
Thinking-on (cap 8{,}192) & 92.7 & 90.7 & 7.09 & $+7.7$ [$+3.7$, $+11.7$] \\
Random steering (average of 5 draws)$^{a}$ & 70.7 & 70.0 & 2.28 & -- \\
\midrule
\multicolumn{5}{@{}l}{\textbf{Steering vectors}} \\
\multicolumn{5}{@{}l}{\quad\emph{Single-layer DiffMeans}} \\
\qquad DiffMean, layer $\times$ strength search & 86.7 & 84.0 & 0.91 & $+1.0$ [$-2.7$, $+4.7$] \\
\qquad DiffMean, answer-start token only & 87.3 & 81.7 & 0.93 & $-1.3$ [$-5.0$, $+2.0$] \\
\qquad DiffMean, fading window & 88.7 & 84.0 & 0.93 & $+1.0$ [$-2.0$, $+4.0$] \\
\qquad DiffMean at the J-lens-selected layer & 86.7 & 83.3 & 0.92 & $+0.3$ [$-4.0$, $+4.7$] \\
\qquad Naive DiffMean $v_{\mathrm{naive}}$ (Equation~\ref{eq:vfull}), answer-start token only & 86.7 & 80.3 & \textbf{0.87} & $-2.7$ [$-7.0$, $+1.3$] \\
\qquad Thinking nudge $v_{\mathrm{nudge}}$ (Equation~\ref{eq:vhard}), answer-start token only & 88.0 & 83.7 & 0.95 & $+0.7$ [$-2.7$, $+4.0$] \\
\multicolumn{5}{@{}l}{\quad\emph{Directions learned by gradient descent}} \\
\qquad Learned direction, last layer & 84.0 & 84.0 & 1.01 & $+1.0$ [$-2.7$, $+4.7$] \\
\qquad Learned per-layer directions, three best layers & 87.3 & 83.3 & 0.94 & $+0.3$ [$-4.0$, $+4.7$] \\
\multicolumn{5}{@{}l}{\quad\emph{Multiple layers steered jointly}} \\
\qquad Three best layers, strengths by coordinate ascent on validation accuracy & 89.3 & 82.0 & 0.93 & $-1.0$ [$-4.7$, $+2.7$] \\
\midrule
\multicolumn{5}{@{}l}{\textbf{Weight edits}} \\
\multicolumn{5}{@{}l}{\quad\emph{Rank-one LP edits of an MLP output matrix}} \\
\qquad LP edit, last layer (sparse, $k{=}8$) & 88.0 & \textbf{85.0} & 0.94 & $\mathbf{+2.0}$ [$-1.7$, $+5.7$] \\
\qquad LP edit, layer $\times$ strength search (sparse) & 85.3 & 80.3 & 1.06 & $-2.7$ [$-6.3$, $+1.0$] \\
\qquad J-lens-linearized LP edit (dense) & 88.7 & 84.3 & 0.93 & $+1.3$ [$-2.3$, $+5.0$] \\
\qquad Joint J-lens-linearized LP edit, on-policy, answer-start token only & 87.3 & 84.3 & 1.03 & $+1.3$ [$-2.3$, $+5.0$] \\
\multicolumn{5}{@{}l}{\quad\emph{Ridge-regression edits}} \\
\qquad Ridge edit, last layer, residual keys & 86.7 & 84.7 & 0.93 & $+1.7$ [$-2.0$, $+5.3$] \\
\qquad Ridge edit, last layer, on-policy & 86.7 & 83.7 & 0.94 & $+0.7$ [$-3.3$, $+4.3$] \\
\qquad Ridge edit, last layer, settings matched to the on-policy fit & 84.7 & 81.7 & 0.94 & $-1.3$ [$-5.0$, $+2.3$] \\
\qquad Ridge edit, layers 7/11/15/19, MLP keys & 89.3 & 79.0 & 0.99 & $-4.0$ [$-8.0$, $-0.3$] \\
\multicolumn{5}{@{}l}{\quad\emph{LP edits at attention sites}} \\
\qquad Joint J-lens-linearized LP edit, attention output projection, on-policy & 85.3 & 83.3 & 0.95 & $+0.3$ [$-3.7$, $+4.3$] \\
\bottomrule
\end{tabular}
\end{adjustbox}
\par\vspace{3pt}
\parbox{\linewidth}{\footnotesize $^{a}$ Average of 5 draws, each adding a random direction at a random layer and strength at every generated position (test accuracies 82.7, 81.3, 19.3, 82.3, and 84.3\%; the third draw loops on 23.3\% of its generations). This row is not ranked.}
\end{table*}

Test accuracies for representative methods are listed in Table~\ref{tab:steer}, and for all \NSteerRows{} selected configurations in Table~\ref{tab:steerfull}.
All evaluated instances are \emph{scripted}, i.e., each vector or weight edit is computed by a fixed procedure (e.g., a difference of means, a linear program, or gradient descent), rather than written by an LLM editor~\citep{takehi2026weightspace,skianis2026wsp}.
Despite validation accuracies of up to \MaxValSteer\%, no selected configuration exceeds \BestSteerAcc\% on test, compared to \OnTest\% for thinking-on.
No method is significantly more accurate than thinking-off.
Furthermore, the mean test accuracy over all selected configurations is \MeanSteerAcc\%, compared to \OffTest\% for thinking-off.
In particular, the standard DiffMean vector scores only \DimGenTest\% at every generated position ($\DimGenDiff$ points), and \AnsStartTest\% at the answer-start token alone.

Larger edits do not help.
The best method is the sparse LP edit at the last layer, at \LpSparseTest\% ($\LpSparseDiff$ points).
In stark contrast, the multi-layer ridge edit has among the highest validation accuracies (\RidgeMultiVal\%), yet is the only method significantly less accurate than thinking-off on test ($\RidgeMultiDiff$ points).
Furthermore, for \NNoPick{} of the \NSteerAll{} arms (e.g., ridge edits at all 28 layers), no configuration passed the selection gate, and these arms default to thinking-off.
Thus, across steering vectors and weight edits of up to millions of parameters, validation gains do not transfer to test (Figure~\ref{fig:tradeoff}, gray points).
This is consistent with \citet{skianis2026wsp}, whose editor-written updates of Qwen2.5-1.5B ``close 69\% of the distance to full prompting'' on GSM8K (their Table 18).
However, agentic editor search, which outperformed scripted constructions on average in their study, was not tested herein.

Like the other WSP configurations, the thinking nudge is also not enough to close the thinking gap.  On held on test questions, $\vhard$ scores \NudgeTest\%---compared to \OffTest\% for thinking-off ($\NudgeDiff$ points)---despite its contrastive isolation of the discrepancy between thinking modes on hard problems.

\subsection{SAND matches thinking-on at lower token costs for small thinking gap models}

\begin{table*}[!htbp]
\centering\small
\caption{SAND and Ablations on GSM8K (Qwen3-1.7B): ``Fire'' is fire rate (i.e., the percentage of test questions on which the thinking-off drafts disagree). ``Tokens'' and ``Steps'' are the mean generated tokens and sequential decode steps per question under cascaded evaluation (Equation~\ref{eq:casc}); -- denotes a count unavailable under this accounting. $\Delta$ is the paired difference to thinking-off in points. In the LP-edit row, the nudge is replaced by an LP-fitted answer-start nudge. Bold marks the best value per column among SAND and its ablations.}
\label{tab:sand}
\setlength{\tabcolsep}{4pt}
\begin{adjustbox}{max width=\linewidth}
\begin{tabular}{@{}lcccccc@{}}
\toprule
Method & Val Acc & Test Acc & Fire & Tokens & Steps & $\Delta$ [95\% CI] \\
\midrule
Thinking-off & 83.3 & 83.0 & 0.0 & 320 & 320 & -- \\
Thinking-on & 92.7 & 90.7 & 100.0 & 2{,}269 & 2{,}269 & $+7.7$ [$+3.7$, $+11.7$] \\
\midrule
Nudge & 88.0 & 83.7 & 0.0 & 303 & 303 & $+0.7$ [$-2.7$, $+4.0$] \\
SAND & 93.3 & 89.7 & 19.7 & 1{,}336 & 1{,}062 & $+6.7$ [$+3.3$, $+10.0$] \\
\midrule
\multicolumn{7}{@{}l}{\emph{Ablations}} \\
\quad SAND (LP edit replacing nudge) & 91.3 & 89.7 & 17.7 & 1{,}270 & 993 & $+6.7$ [$+3.3$, $+10.0$] \\
\quad Intermediate-value trigger & 92.7 & 89.3 & 32.7 & -- & -- & $+6.3$ [$+3.0$, $+9.7$] \\
\quad Intermediate trigger + lookahead & 91.3 & 86.3 & 32.7 & -- & -- & $+3.3$ [$+0.0$, $+6.7$] \\
\bottomrule
\end{tabular}
\end{adjustbox}
\end{table*}

\begin{figure}[!htbp]
\centering
\includegraphics[width=0.78\linewidth]{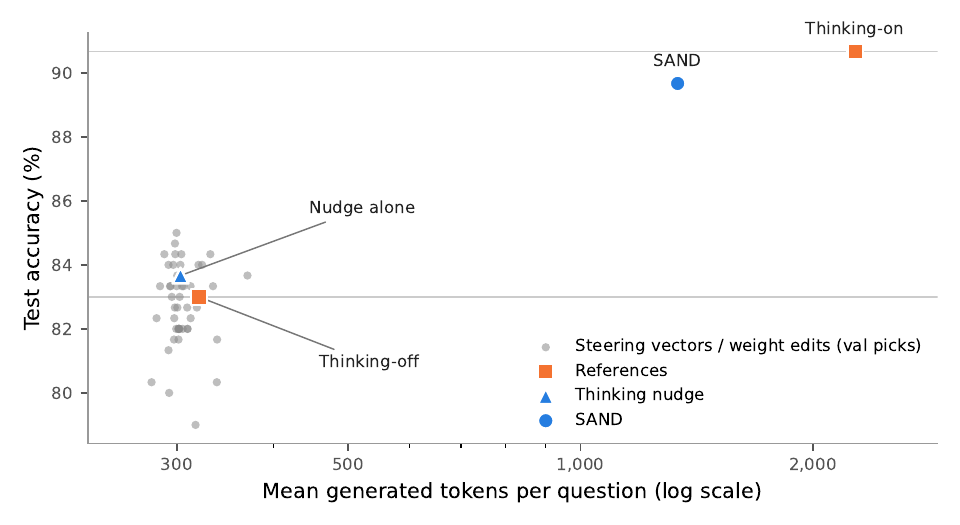}
\caption{SAND Approaches Thinking-On Accuracy at Three-Fifths of Its Tokens (Qwen3-1.7B, GSM8K Test): Steering vectors and weight edits (gray; the \NSteerRows{} configurations of Table~\ref{tab:steerfull}) remain near thinking-off accuracy. The x-axis is the mean number of generated tokens per question over all decoded rows (log scale; cascaded for SAND, Equation~\ref{eq:casc}), and the y-axis is test accuracy.}
\label{fig:tradeoff}
\end{figure}

Results for SAND are listed in Table~\ref{tab:sand} and displayed in Figure~\ref{fig:tradeoff}.
SAND reaches \SandTest\% test accuracy, $\SandDiff$ points over thinking-off.
SAND thus recovers \SandGapClosed\% of the \GapTest-point thinking gap, while invoking thinking-on for only \SandFire\% of questions.  For the latter,
SAND generates an average \SandTokCasc{} tokens per question in \SandStepsCasc{} decode steps, i.e., \SandCascOverOn\% of thinking-on's \OnTok{} tokens and \SandStepsCascOverRunOn\% of its decode steps.
Thus, SAND generates roughly three-fifths of thinking-on's tokens, with no significant difference in test accuracy between the two.

\paragraph{Ablations.}
We ablate three important SAND mechanisms in Table~\ref{tab:sand}.
Both \emph{intermediate-value trigger} and \emph{intermediate trigger + lookahead} ablate SAND's choice of checking the two thinking-off drafts' final answer for disagreement.
The \emph{intermediate-value trigger} compares the drafts' intermediate values (i.e., the numbers written after ``=''), and thus invokes thinking-on earlier.
However, it fires on 32.7\% of questions, compared to \SandFire\% for SAND, and scores worse (\InterTest\%).
The \emph{intermediate trigger + lookahead} instead checks thinking-on's partial reasoning trace at the moment of disagreement: if exactly one of the two disagreeing values already appears in the trace, that
draft's answer is returned and thinking-on is stopped, which lowers accuracy to \LookTest\%.
Thus, comparing final answers and invoking thinking-on only upon disagreement provides the best trade-off among the evaluated variants.
Finally, SAND's use of the nudge vector as the second thinking-off draft is ablated by using instead using top-performing LP edit from Table~\ref{tab:steerfull}.  We note that both score the same on test, while the use of the nudge vector produces a higher validation gain.

\paragraph{Further models.}
SAND results for all three models are listed in Table~\ref{tab:sandall}.
SAND recovers 95\% and 93\% of the thinking gap for Qwen3-0.6B and MiniCPM5-1B, respectively, compared to \SandGapClosed\% for Qwen3-1.7B.
However, the drafts of both models disagree more often, at fire rates of \SixSandFire\% and \McSandFire\%, compared to \SandFire\% for Qwen3-1.7B.
Thus, SAND's token savings shrink for these models, to \SixSandTokOverOn\% and \McSandTokOverOn\% of thinking-on's tokens, respectively.

\begin{table*}[!htbp]
\centering\small
\caption{SAND on GSM8K per Model: Accuracies (\%) are over the same \NVal{} validation and \NTest{} test questions for every model, and ``Fire'', ``Tokens'', and $\Delta$ are as in Table~\ref{tab:sand}. Each model's nudge is its SAND pick (Appendix~\ref{app:selection}); ``Nudge'' applies it alone, and ``SAND'' uses it as the second draft. Bold marks the best test accuracy among each model's steered rows.}
\label{tab:sandall}
\begin{tabular}{@{}clccccc@{}}
\toprule
Model & Method & Val Acc & Test Acc & Tokens & Fire & $\Delta$ [95\% CI]\\
\midrule
\multirow{4}{*}{Qwen3-1.7B} & Thinking-off & 83.3 & 83.0 & 320 & 0.0 & -- \\
 & Thinking-on & 92.7 & 90.7 & 2{,}269 & 100.0 & $+7.7$ [$+3.7$, $+11.7$] \\
\cmidrule(l){2-7}
 & \quad Nudge & 88.0 & 83.7 & 303 & 0.0 & $+0.7$ [$-2.7$, $+4.0$] \\
 & \quad SAND & 93.3 & \textbf{89.7} & 1{,}336 & 19.7 & $+6.7$ [$+3.3$, $+10.0$] \\
\midrule
\multirow{4}{*}{Qwen3-0.6B} & Thinking-off & 64.7 & 59.0 & 254 & 0.0 & -- \\
 & Thinking-on & 82.7 & 79.0 & 1{,}783 & 100.0 & $+20.0$ [$+15.0$, $+25.0$] \\
\cmidrule(l){2-7}
 & \quad Nudge & 67.3 & 62.0 & 254 & 0.0 & $+3.0$ [$-2.0$, $+8.0$] \\
 & \quad SAND & 82.0 & \textbf{78.0} & 1{,}609 & 47.0 & $+19.0$ [$+14.3$, $+23.7$] \\
\midrule
\multirow{4}{*}{MiniCPM5-1B} & Thinking-off & 75.3 & \OmtMcOneOff & 373 & 0.0 & -- \\
 & Thinking-on & 87.3 & \OmtMcOneOn & \McOnTok & 100.0 & $\OmtMcOneGap$ [$\OmtMcOneLo$, $\OmtMcOneHi$] \\
\cmidrule(l){2-7}
 & \quad Nudge & 79.3 & 67.0 & 268 & 0.0 & $+2.0$ [$-3.7$, $+7.7$] \\
 & \quad SAND & \McSandVal & \textbf{\McSandTest} & \McSandTok & \McSandFire & $\McSandDiff$ [$\McSandLo$, $\McSandHi$] \\
\bottomrule
\end{tabular}
\end{table*}

\begin{table*}[!htbp]
\centering\small
\caption{SAND on MATH-500 Levels 1--4 per Model: ``Test Acc'' (\%) is over the \MhNHead{} level 1--4 questions, and ``Fire'', ``Tokens'', and $\Delta$ are as in Table~\ref{tab:sand}.  Each nudge is fit on GSM8K data, not MATH-500.}
\label{tab:mathall}
\begin{tabular}{@{}clcccc@{}}
\toprule
Model & Method & Test Acc & Tokens & Fire & $\Delta$ [95\% CI]\\
\midrule
\multirow{4}{*}{Qwen3-1.7B} & Thinking-off & 77.5 & 634 & 0.0 & -- \\
 & Thinking-on & 89.7 & 3{,}955 & 100.0 & $+12.2$ [$+6.6$, $+17.8$] \\
\cmidrule(l){2-6}
 & \quad Nudge & 78.9 & 620 & 0.0 & $+1.4$ [$-4.2$, $+7.0$] \\
 & \quad SAND & \textbf{90.1} & 2{,}817 & 26.3 & $+12.7$ [$+8.0$, $+17.8$] \\
\midrule
\multirow{4}{*}{Qwen3-0.6B} & Thinking-off & 58.7 & 502 & 0.0 & -- \\
 & Thinking-on & 78.4 & 4{,}023 & 100.0 & $+19.7$ [$+13.1$, $+26.3$] \\
\cmidrule(l){2-6}
 & \quad Nudge & 51.2 & 469 & 0.0 & $-7.5$ [$-14.6$, $-0.5$] \\
 & \quad SAND & \textbf{76.1} & 3{,}471 & 49.3 & $+17.4$ [$+11.7$, $+23.0$] \\
\midrule
\multirow{4}{*}{MiniCPM5-1B} & Thinking-off & 56.8 & 643 & 0.0 & -- \\
 & Thinking-on & 87.8 & 4{,}502 & 100.0 & $+31.0$ [$+24.4$, $+37.6$] \\
\cmidrule(l){2-6}
 & \quad Nudge & 62.0 & 586 & 0.0 & $+5.2$ [$-1.4$, $+11.7$] \\
 & \quad SAND & \textbf{84.5} & 4{,}242 & 51.2 & $+27.7$ [$+21.6$, $+33.8$] \\
\bottomrule
\end{tabular}
\end{table*}

\paragraph{MATH-500.}
SAND results on MATH-500 are listed in Table~\ref{tab:mathall}.
Using the configurations fit on GSM8K, SAND recovers the full thinking gap for Qwen3-1.7B, and 88\% and 89\% of it for Qwen3-0.6B and MiniCPM5-1B, respectively.
Token savings again follow the fire rate seen for GSM8K:
SAND generates \MhHSandTokOverOn\%, 86\%, and 94\% of thinking-on's tokens, at fire rates of \MhHSandFire\%, 49.3\%, and 51.2\%, respectively.

Across all evaluated models, SAND's savings must thus come from faster decoding rather than fewer tokens.

\subsection{QuickSAND reduces the wall-clock time of SAND}
\label{sec:speed}

To achieve faster decoding (and, thus, higher throughput), rather than fewer tokens, we successively optimized SAND's inference engine, resulting in QuickSAND (Section~\ref{sec:quicksand}).
Runtimes for all methods are listed in Tables~\ref{tab:runtimegsm} and~\ref{tab:runtimemath}.
On GSM8K, QuickSAND is 2.51, 1.57, and 2.63 times faster than thinking-on alone for Qwen3-1.7B, Qwen3-0.6B, and MiniCPM5-1B, respectively.
In contrast, SAND is only 2.25, 1.18, and 0.81 times faster.

\begin{table*}[!htbp]
\centering\small
\caption{Runtime on GSM8K ($n = \NTest$): ``Wall'' is the total wall-clock time, in seconds, to answer all test questions. ``Thinking-on speed-up'' is how many times faster a method finishes compared to thinking-on alone. ``Tokens/s'' are listed for the thinking-off pass (for SAND and QuickSAND, both drafts) and the thinking-on pass (for QuickSAND, the fired questions only). Bold marks the best value per column within each model.}
\label{tab:runtimegsm}

\setlength{\tabcolsep}{4pt}
\begin{adjustbox}{max width=\linewidth}
\begin{tabular}{@{}llccccc@{}}
\toprule
& & & & & \multicolumn{2}{c}{Tokens/s} \\
\cmidrule(lr){6-7}
Model & Method & Test Acc & Wall (s) & Thinking-on speed-up & Thinking-off & Thinking-on \\
\midrule
Qwen3-1.7B & Thinking-off alone & 83.0 & 297 & $19.38\times$ & 292 & -- \\
 & Thinking-on alone & 90.7 & 5{,}759 & -- & -- & 123 \\
 & SAND & 89.7 & 2{,}559 & $2.25\times$ & 334 & 123 \\
 & QuickSAND & \textbf{91.0} & \textbf{2{,}295} & $2.51\times$ & \textbf{369} & \textbf{126} \\
\midrule
Qwen3-0.6B & Thinking-off alone & 59.0 & 168 & $14.93\times$ & 456 & -- \\
 & Thinking-on alone & 79.0 & 2{,}515 & -- & -- & 213 \\
 & SAND & 78.0 & 2{,}136 & $1.18\times$ & 518 & 213 \\
 & QuickSAND & \textbf{79.7} & \textbf{1{,}599} & $1.57\times$ & \textbf{651} & \textbf{252} \\
\midrule
MiniCPM5-1B & Thinking-off alone & 65.0 & 638 & $7.50\times$ & 164 & -- \\
 & Thinking-on alone & 83.7 & 4{,}788 & -- & -- & 153 \\
 & SAND & 82.3 & 5{,}897 & $0.81\times$ & 168 & 153 \\
 & QuickSAND & \textbf{84.0} & \textbf{1{,}820} & $2.63\times$ & \textbf{347} & \textbf{341} \\
\bottomrule
\end{tabular}
\end{adjustbox}
\end{table*}

On MATH-500, QuickSAND is 2.94, 1.62, and 1.42 times faster, compared to 1.76, 1.37, and 0.99 times for SAND.
In particular, for MiniCPM5-1B on GSM8K, SAND is slower than thinking-on alone (5{,}897 versus 4{,}788 seconds), while QuickSAND completes the run in 1{,}820 seconds.
Furthermore, QuickSAND raises the decode throughput of both passes for every model and benchmark, and no QuickSAND accuracy differs significantly from that of its SAND run.
Thus, QuickSAND turns SAND's token savings into wall-clock savings for every model and benchmark.

\begin{table*}[!htbp]
\centering\small
\caption{Runtime on MATH-500 Levels 1--4 ($n = \MhNHead$): Columns and marks are as in Table~\ref{tab:runtimegsm}.}
\label{tab:runtimemath}
\setlength{\tabcolsep}{4pt}
\begin{adjustbox}{max width=\linewidth}
\begin{tabular}{@{}llccccc@{}}
\toprule
& & & & & \multicolumn{2}{c}{Tokens/s} \\
\cmidrule(lr){6-7}
Model & Method & Test Acc & Wall (s) & Thinking-on speed-up & Thinking-off & Thinking-on \\
\midrule
Qwen3-1.7B & Thinking-off alone & 77.5 & 649 & $23.92\times$ & 200 & -- \\
 & Thinking-on alone & 89.7 & 15{,}531 & -- & -- & 56 \\
 & SAND & \textbf{90.1} & 8{,}813 & $1.76\times$ & 151 & 56 \\
 & QuickSAND & 88.7 & \textbf{5{,}287} & $2.94\times$ & \textbf{263} & \textbf{72} \\
\midrule
Qwen3-0.6B & Thinking-off alone & 58.7 & 300 & $18.56\times$ & 368 & -- \\
 & Thinking-on alone & \textbf{78.4} & 5{,}575 & -- & -- & 154 \\
 & SAND & 76.1 & 4{,}055 & $1.37\times$ & 536 & 154 \\
 & QuickSAND & 75.6 & \textbf{3{,}447} & $1.62\times$ & \textbf{550} & \textbf{162} \\
\midrule
MiniCPM5-1B & Thinking-off alone & 56.8 & 427 & $11.19\times$ & 299 & -- \\
 & Thinking-on alone & \textbf{87.8} & 4{,}778 & -- & -- & 201 \\
 & SAND & 84.5 & 4{,}828 & $0.99\times$ & 286 & 201 \\
 & QuickSAND & 85.9 & \textbf{3{,}373} & $1.42\times$ & \textbf{409} & \textbf{234} \\
\bottomrule
\end{tabular}
\end{adjustbox}
\par\vspace{3pt}
\end{table*}

\section{Conclusions and Future Work}
\label{sec:conclusion}

In this work, we've shown that scripted WSP instances do not close the thinking gap of the hybrid reasoning model Qwen3-1.7B alone.
Across \NSteerAll{} instances on GSM8K, the best reaches only \BestSteerAcc\% test accuracy, compared to \OffTest\% for thinking-off and \OnTest\% for thinking-on.
We've shown that the naive DiffMean between the two modes splits into a term contrasting easy versus hard questions purely under thinking-off, and a term contrasting performance across thinking modes purely on hard questions (i.e., the thinking nudge).
Furthermore, we've shown that, applied alone, the nudge does not beat thinking-off (\NudgeTest\% compared to \OffTest\%).

To thus close the thinking gap for hybrid reasoning models, we've introduced SAND, a decoding algorithm which only invokes thinking when plain and nudged thinking-off drafts disagree.
For Qwen3-1.7B, we've shown that SAND reaches \SandTest\% test accuracy, matching thinking-on with only \SandCascOverOn\% of its tokens.
For Qwen3-0.6B and MiniCPM5-1B, we've shown that SAND recovers 95\% and 93\% of the thinking gap, respectively, yet saves fewer tokens, as their thinking gap is greater than that of Qwen3-1.7B.
To demonstrate the generalizability of this framework, we evaluated SAND with the GSM8K fit nudge on MATH-500 across all three models.  We've shown that for MATH-500, SAND also recovers 88--104\% of the thinking gap on MATH-500 across all three models.  Yet, as in GSM8K, SAND's token savings on MATH-500 are less significant for models with wider thinking gaps.

To thus take of advantage of SAND's concurrency rather than focus on token savings, we've introduced QuickSAND, a highly optimized paged decoding engine for Apple silicon hardware.  We've shown that across all three evaluated models and both benchmarks, QuickSand is capable of reasoning-level performance while reducing overall thinking-on runtimes by 30\%--66\%.

There are several exciting avenues for future work.
We plan to evaluate SAND across additional hybrid reasoning models and reasoning benchmarks.
Furthermore, we plan to extend SAND to models whose thinking mode fails outright.
For Qwen3.5-0.8B, 83.3\% of thinking-on generations hit the token cap, leaving thinking-on 40.3 points less accurate than thinking-off (Table~\ref{tab:q35gap}).
Strikingly, the Astra edit of \citet{takehi2026weightspace}, a single direction written into the MLPs of two layers, repairs these loops: only 2.7\% of edited thinking-on generations hit the cap, and thinking-on
becomes 13.0 points more accurate than thinking-off.
Thus, where the WSP instances of Section~\ref{sec:results} failed to replace thinking, the Astra edit repairs it.
As SAND requires only that thinking-on be more accurate than thinking-off, it naturally extends to this case, i.e., the edit is applied to SAND's thinking-on row alone, and the thinking nudge is refit against the
edited thinking-on.  Finally, in perhaps the most exciting plan for future work, we will explore weight-space programming in both roles at once: edits which repair a model's thinking, and nudges which decide when to use it.

\section{Related Work}
\label{sec:related}

\paragraph{Weight-space programming.}
\citet{takehi2026weightspace} introduced WSP, wherein a frontier LLM reads and writes a network's weights directly.
Subsequently, \citet{skianis2026wsp} showed that such LLM editors may edit a small model's weights without gradients, such that it performs an in-context learning task without examples in the prompt.
In most runs, the editors measure the in-context task vector (i.e., the few-shot minus zero-shot residual at the final prompt token) and write it into the weights.
Their scripted constructions matched the editors on some tasks, yet were far weaker on average (their Table 1).

Separately, \citet{barry2026wslp} rebuilt an editor-written weight edit of \citet{takehi2026weightspace} with a linear program, and showed that a plain steering vector recovers nearly all of its gain.
MEMIT~\citep{meng2022memit} similarly writes weight edits in closed form.
However, these works write a prompt-induced shift or repair a failure mode, rather than a reasoning mode.
In contrast, we test whether scripted WSP instances close the thinking gap of a hybrid model, and show that none does so alone.

\paragraph{Speculative execution and early exit.}
Speculative decoding~\citep{leviathan2023speculative} and its cascade variants~\citep{narasimhan2024cascades} run an expensive model's verification alongside a cheap drafter.
\citet{pan2025specreason} and \citet{valluri2026ssr} applied speculation to reasoning steps and partial reasoning traces, respectively.
Separately, early-exit methods stop thinking once a trial answer is confident~\citep{yang2025deer} or has converged~\citep{liu2025convergence}.
Algorithm~\ref{alg:sand} is closest in spirit, yet its thinking-on row is stopped by an agreement check between two thinking-off rows, rather than by signals from the reasoning trace itself.

\section{Limitations}
\label{sec:limitations}

First, all SAND results are for three models, two benchmarks, and a single generation seed, so the reported significance reflects question sampling only.
The WSP comparison covers Qwen3-1.7B and scripted instances only; agentic LLM-editor search~\citep{skianis2026wsp} was not tested.

Second, SAND applies only where thinking-on is more accurate than thinking-off.
Of the six further models of Table~\ref{tab:othermodels}, only Qwen3-0.6B and MiniCPM5-1B display a significant gap, and we make no claim about further models.
SAND's token savings also depend on how often its drafts agree.

Finally, the MATH-500 headline is restricted to levels 1--4, a choice made for compute cost after partial results had been seen.

\bibliographystyle{plainnat}
\bibliography{refs}

@misc{wang2026closerlook,
    title        = {A Closer Look at ``{Sparks of Weight-Space Programming}''},
    author       = {Wang, Zhi and Hsu, Brandon and Wang, Tianhao and Belkin, Mikhail},
    year         = {2026},
    month        = nov,
    howpublished = {\url{https://www.lesswrong.com/posts/PD8Hmzro4N3piJSMP/a-closer-look-at-sparks-of-weight-space-programming}},
    note         = {LessWrong post}
}

@article{hsu2026clas,
    title   = {Contextual Linear Activation Steering of Language Models},
    author  = {Hsu, Brandon and Beaglehole, Daniel and Radhakrishnan, Adityanarayanan and Belkin, Mikhail},
    journal = {arXiv preprint arXiv:2604.24693},
    year    = {2026}
}

@article{yang2025qwen3,
  title   = {Qwen3 Technical Report},
  author  = {Yang, An and Li, Anfeng and Yang, Baosong and Zhang, Beichen and Hui, Binyuan and Zheng, Bo and Yu, Bowen and Gao, Chang and Huang, Chengen and Lv, Chenxu and Zheng, Chujie and Liu, Dayiheng and others},
  journal = {arXiv preprint arXiv:2505.09388},
  year    = {2025}
}

@article{cobbe2021gsm8k,
  title   = {Training Verifiers to Solve Math Word Problems},
  author  = {Cobbe, Karl and Kosaraju, Vineet and Bavarian, Mohammad and Chen, Mark and Jun, Heewoo and Kaiser, Lukasz and Plappert, Matthias and Tworek, Jerry and Hilton, Jacob and Nakano, Reiichiro and Hesse, Christopher and Schulman, John},
  journal = {arXiv preprint arXiv:2110.14168},
  year    = {2021}
}

@article{panickssery2023caa,
  title   = {Steering {L}lama 2 via Contrastive Activation Addition},
  author  = {Panickssery, Nina and Gabrieli, Nick and Schulz, Julian and Tong, Meg and Hubinger, Evan and Turner, Alexander Matt},
  journal = {arXiv preprint arXiv:2312.06681},
  year    = {2023}
}

@article{turner2023actadd,
  title   = {Steering Language Models With Activation Engineering},
  author  = {Turner, Alexander Matt and Thiergart, Lisa and Leech, Gavin and Udell, David and Vazquez, Juan J. and Mini, Ulisse and MacDiarmid, Monte},
  journal = {arXiv preprint arXiv:2308.10248},
  year    = {2023}
}

@article{zou2023repe,
  title   = {Representation Engineering: A Top-Down Approach to {AI} Transparency},
  author  = {Zou, Andy and Phan, Long and Chen, Sarah and Campbell, James and Guo, Phillip and Ren, Richard and Pan, Alexander and Yin, Xuwang and Mazeika, Mantas and Dombrowski, Ann-Kathrin and Goel, Shashwat and Li, Nathaniel and others},
  journal = {arXiv preprint arXiv:2310.01405},
  year    = {2023}
}

@inproceedings{li2023iti,
  title     = {Inference-Time Intervention: Eliciting Truthful Answers from a Language Model},
  author    = {Li, Kenneth and Patel, Oam and Vi{\'e}gas, Fernanda and Pfister, Hanspeter and Wattenberg, Martin},
  booktitle = {Advances in Neural Information Processing Systems (NeurIPS)},
  year      = {2023}
}

@inproceedings{lee2025cast,
  title     = {Programming Refusal with Conditional Activation Steering},
  author    = {Lee, Bruce W. and Padhi, Inkit and Ramamurthy, Karthikeyan Natesan and Miehling, Erik and Dognin, Pierre and Nagireddy, Manish and Dhurandhar, Amit},
  booktitle = {International Conference on Learning Representations (ICLR)},
  year      = {2025}
}

@article{arditi2024refusal,
  title   = {Refusal in Language Models Is Mediated by a Single Direction},
  author  = {Arditi, Andy and Obeso, Oscar and Syed, Aaquib and Paleka, Daniel and Panickssery, Nina and Gurnee, Wes and Nanda, Neel},
  journal = {arXiv preprint arXiv:2406.11717},
  year    = {2024}
}

@article{meng2022memit,
  title   = {Mass-Editing Memory in a Transformer},
  author  = {Meng, Kevin and Sharma, Arnab Sen and Andonian, Alex and Belinkov, Yonatan and Bau, David},
  journal = {arXiv preprint arXiv:2210.07229},
  year    = {2022}
}

@article{wollschlager2025geometry,
  title   = {The Geometry of Refusal in Large Language Models: Concept Cones and Representational Independence},
  author  = {Wollschl{\"a}ger, Tom and Elstner, Jannes and Geisler, Simon and Cohen-Addad, Vincent and G{\"u}nnemann, Stephan and Gasteiger, Johannes},
  journal = {arXiv preprint arXiv:2502.17420},
  year    = {2025}
}

@article{skianis2026wsp,
  title   = {Weight-Space Programming Writes In-Context Learning and Matches Fine-Tuning in Language Models},
  author  = {Skianis, Konstantinos and Likas, Aristidis},
  journal = {arXiv preprint arXiv:2611.26841},
  year    = {2026}
}

@misc{barry2026wslp,
  title        = {Can a Linear Program Do Weight-Space Programming?},
  author       = {Barry, Nathan},
  year         = {2026},
  month        = nov,
  howpublished = {\url{https://nathan.rs/posts/weight-space-lp}}
}

@article{gurnee2026workspace,
  title   = {Verbalizable Representations Form a Global Workspace in Language Models},
  author  = {Gurnee, Wes and Sofroniew, Nicholas and others},
  journal = {Transformer Circuits Thread},
  year    = {2026},
  note    = {\url{https://transformer-circuits.pub/2026/workspace/index.html}}
}

@article{ma2025nothinking,
  title   = {Reasoning Models Can Be Effective Without Thinking},
  author  = {Ma, Wenjie and He, Jingxuan and Snell, Charlie and Griggs, Tyler and Min, Sewon and Zaharia, Matei},
  journal = {arXiv preprint arXiv:2504.09858},
  year    = {2025}
}

@article{yang2025deer,
  title   = {Dynamic Early Exit in Reasoning Models},
  author  = {Yang, Chenxu and Si, Qingyi and Duan, Yongjie and Zhu, Zheliang and Zhu, Chenyu and Li, Qiaowei and Chen, Minghui and Lin, Zheng and Wang, Weiping},
  journal = {arXiv preprint arXiv:2504.15895},
  year    = {2025}
}

@article{liu2025convergence,
  title   = {Answer Convergence as a Signal for Early Stopping in Reasoning},
  author  = {Liu, Xin and Wang, Lu},
  journal = {arXiv preprint arXiv:2506.02536},
  year    = {2025}
}

@article{valluri2026ssr,
  title   = {Self-Speculation for Faster Reasoning Models},
  author  = {Valluri, Ravisri and Nguyen, Tung and Grover, Aditya},
  journal = {arXiv preprint arXiv:2608.20359},
  year    = {2026}
}

@article{narasimhan2024cascades,
  title   = {Faster Cascades via Speculative Decoding},
  author  = {Narasimhan, Harikrishna and Jitkrittum, Wittawat and Rawat, Ankit Singh and Kim, Seungyeon and Gupta, Neha and Menon, Aditya Krishna and Kumar, Sanjiv},
  journal = {arXiv preprint arXiv:2405.19261},
  year    = {2024}
}

@inproceedings{leviathan2023speculative,
  title     = {Fast Inference from Transformers via Speculative Decoding},
  author    = {Leviathan, Yaniv and Kalman, Matan and Matias, Yossi},
  booktitle = {International Conference on Machine Learning (ICML)},
  year      = {2023}
}

@article{pan2025specreason,
  title   = {{S}pec{R}eason: Fast and Accurate Inference-Time Compute via Speculative Reasoning},
  author  = {Pan, Rui and Dai, Yinwei and Zhang, Zhihao and Oliaro, Gabriele and Jia, Zhihao and Netravali, Ravi},
  journal = {arXiv preprint arXiv:2504.07891},
  year    = {2025}
}

@inproceedings{venhoff2025base,
  title     = {Base Models Know How to Reason, Thinking Models Learn When},
  author    = {Venhoff, Constantin and Arcuschin, Iv{\'a}n and Torr, Philip and Conmy, Arthur and Nanda, Neel},
  booktitle = {International Conference on Machine Learning (ICML)},
  year      = {2026},
  note      = {arXiv:2510.07364}
}

@article{wu2026jacobian,
  title   = {A Brief Write Induces Sustained Reasoning: {J}acobian Steering of Reasoning Modes},
  author  = {Wu, Yicun and Gu, Tianyang and Xia, Shuren and Ortiz, Jorge},
  journal = {arXiv preprint arXiv:2612.02867},
  year    = {2026}
}

@misc{takehi2026weightspace,
  title        = {Sparks of Weight-Space Programming: {LLMs} can natively read \& write neural network weights},
  author       = {Takehi, Rikiya and Teoh, Jayden and Zhang, Alex and Khattab, Omar},
  year         = {2026},
  month        = nov,
  howpublished = {\url{https://rikiyat.github.io/blog/weight-space-programming/}},
  note         = {Blog post}
}

@article{hendrycks2021math,
  title     = {Measuring Mathematical Problem Solving With the {MATH} Dataset},
  author    = {Hendrycks, Dan and Burns, Collin and Kadavath, Saurav and Arora, Akul and Basart, Steven and Tang, Eric and Song, Dawn and Steinhardt, Jacob},
  journal   = {arXiv preprint arXiv:2103.03874},
  year      = {2021},
  note      = {NeurIPS 2021}
}

@article{lightman2023verify,
  title   = {Let's Verify Step by Step},
  author  = {Lightman, Hunter and Kosaraju, Vineet and Burda, Yura and Edwards, Harri and Baker, Bowen and Lee, Teddy and Leike, Jan and Schulman, John and Sutskever, Ilya and Cobbe, Karl},
  journal = {arXiv preprint arXiv:2305.20050},
  year    = {2023}
}

@article{bengio2015scheduled,
  title   = {Scheduled Sampling for Sequence Prediction with Recurrent Neural Networks},
  author  = {Bengio, Samy and Vinyals, Oriol and Jaitly, Navdeep and Shazeer, Noam},
  journal = {arXiv preprint arXiv:1506.03099},
  year    = {2015}
}

@article{ranzato2015sequence,
  title   = {Sequence Level Training with Recurrent Neural Networks},
  author  = {Ranzato, Marc'Aurelio and Chopra, Sumit and Auli, Michael and Zaremba, Wojciech},
  journal = {arXiv preprint arXiv:1511.06732},
  year    = {2015}
}

@inproceedings{ross2011dagger,
  title     = {A Reduction of Imitation Learning and Structured Prediction to No-Regret Online Learning},
  author    = {Ross, Stephane and Gordon, Geoffrey J. and Bagnell, J. Andrew},
  booktitle = {International Conference on Artificial Intelligence and Statistics (AISTATS)},
  year      = {2011}
}

@inproceedings{kwon2023pagedattention,
  title     = {Efficient Memory Management for Large Language Model Serving with {P}aged{A}ttention},
  author    = {Kwon, Woosuk and Li, Zhuohan and Zhuang, Siyuan and Sheng, Ying and Zheng, Lianmin and Yu, Cody Hao and Gonzalez, Joseph E. and Zhang, Hao and Stoica, Ion},
  booktitle = {Proceedings of the 29th Symposium on Operating Systems Principles (SOSP)},
  pages     = {611--626},
  year      = {2023}
}

@article{williams1989teacherforcing,
    title   = {A Learning Algorithm for Continually Running Fully Recurrent Neural Networks},
    author  = {Williams, Ronald J. and Zipser, David},
    journal = {Neural Computation},
    volume  = {1},
    number  = {2},
    pages   = {270--280},
    year    = {1989},
    doi     = {10.1162/neco.1989.1.2.270}
}

@article{wei2022chain,
  title={Chain-of-thought prompting elicits reasoning in large language models},
  author={Wei, Jason and Wang, Xuezhi and Schuurmans, Dale and Bosma, Maarten and Xia, Fei and Chi, Ed and Le, Quoc V and Zhou, Denny and others},
  journal={Advances in neural information processing systems},
  volume={35},
  pages={24824--24837},
  year={2022}
}

@article{su2025between,
  title={Between underthinking and overthinking: An empirical study of reasoning length and correctness in llms},
  author={Su, Jinyan and Healey, Jennifer and Nakov, Preslav and Cardie, Claire},
  journal={arXiv preprint arXiv:2505.00127},
  year={2025}
}

@misc{mlx2023,
    author       = {Hannun, Awni and Digani, Jagrit and Katharopoulos, Angelos and Collobert, Ronan},
    title        = {{MLX}: Efficient and Flexible Machine Learning on {A}pple Silicon},
    year         = {2023},
    howpublished = {\url{https://github.com/ml-explore}}
}

\appendix

\section{Proof of Theorem~\ref{thm:split}}
\label{app:split}

\begin{proof}
Substituting $\hon(q) = \hoff(q) + d^{L}(q)$ for $q \in \cH$ in Equation~\ref{eq:vfull}, and noting that $\vhard$ is the mean of $d^{L}(q)$ over $\cH$, gives $\vfull = (|\cE| \mu_{\cE} + |\cH| \mu_{\cH}) / (|\cE| + |\cH|) - \mu_{\cH} + |\cH|\, \vhard / (|\cE| + |\cH|)$. Collecting the terms in $\mu_{\cH}$ yields the claim.
\end{proof}

\section{Cascaded SAND}
\label{app:sandcasc}

Algorithm~\ref{alg:sandcasc} details the cascade used for all batched evaluations.
The first pass decodes both drafts for every question.
The second pass decodes thinking-on only for the set $\mathcal{F}$ of questions which fail the agreement check of Algorithm~\ref{alg:sand}.
Each pass has its own batch size, i.e., $B_{\mathrm{d}}$ and $B_{\mathrm{f}}$.
The released code supports both the cascade (the default for batched runs) and the live mode of Algorithm~\ref{alg:sand}, which is intended for interactive use.

Let $A \in \{0, 1\}$ indicate agreement, and let $n_{\mathrm{off}}$, $n_{\mathrm{nud}}$, and $n_{\mathrm{on}}$ be the numbers of tokens the three rows generate when decoded to completion.
The cascade then costs
\begin{equation}
\text{tokens}_{\text{casc}} = n_{\mathrm{off}} + n_{\mathrm{nud}} + (1 - A)\, n_{\mathrm{on}}, \qquad
\text{steps}_{\text{casc}} = n_{\mathrm{d}} + (1 - A)\, n_{\mathrm{on}},
\label{eq:casc}
\end{equation}
where $n_{\mathrm{d}} = \max(n_{\mathrm{off}}, n_{\mathrm{nud}})$ is the step at which both drafts have finished.
All token and step counts herein are calculated using Equation~\ref{eq:casc}.

\begin{algorithm}
[!htbp]
\caption{Cascaded SAND, batched setting}
\label{alg:sandcasc}
\begin{algorithmic}[1]
\Require questions $\mathcal{Q}$; model $\pi_\theta$; nudge $\vhard$ at layer $L$; answer extractor $\mathrm{ans}(\cdot)$, with $\mathrm{ans}(r) = \bot$ if row $r$ yields no extractable answer; batch sizes $B_{\mathrm{d}}$ and $B_{\mathrm{f}}$
\For{each $q \in \mathcal{Q}$, with at most $B_{\mathrm{d}}$ concurrent rows} \Comment{pass 1: drafts}
  \State Prefill $x_{\mathrm{off}}(q)$ once; fork the cache into rows $r_{\mathrm{off}}(q)$ and $r_{\mathrm{nud}}(q)$
  \State At the answer-start token of $r_{\mathrm{nud}}(q)$ only: $h^{L} \leftarrow h^{L} + \vhard$
  \State Decode $r_{\mathrm{off}}(q)$ and $r_{\mathrm{nud}}(q)$ to completion
\EndFor
\State $\mathcal{F} \leftarrow \{ q \in \mathcal{Q} : \mathrm{ans}(r_{\mathrm{off}}(q)) \neq \mathrm{ans}(r_{\mathrm{nud}}(q)) \text{ or } \mathrm{ans}(r_{\mathrm{off}}(q)) = \bot \}$ \Comment{disagreement or $\bot$: think}
\For{each $q \in \mathcal{F}$, with at most $B_{\mathrm{f}}$ concurrent rows} \Comment{pass 2: thinking-on}
  \State Prefill the thinking-on prompt of $q$ into row $r_{\mathrm{on}}(q)$; decode $r_{\mathrm{on}}(q)$ to completion
\EndFor
\State \Return $\mathrm{ans}(r_{\mathrm{on}}(q))$ for each $q \in \mathcal{F}$, and $\mathrm{ans}(r_{\mathrm{off}}(q))$ for each $q \in \mathcal{Q} \setminus \mathcal{F}$
\end{algorithmic}
\end{algorithm}

\section{QuickSAND Successive Optimizations}
\label{app:quicksand}

Each optimization is stated relative to SAND's original mlx-vlm (padded) engine.
\begin{enumerate}
\item \emph{Paged KV cache}: each row's keys and values are stored in 32-token blocks drawn from a shared pool, as in PagedAttention~\citep{kwon2023pagedattention}. The cache thus grows with the sum of the row lengths, rather than with the number of rows times the longest row (mlx-vlm's \texttt{BatchKVCache} left-pads every row).
\item \emph{Preallocated pool}: the pool is one key buffer and one value buffer per layer, allocated once per pass. Each decoded token is written to its row's next slot, rather than the cache being regrown by concatenation every 256 tokens.
\item \emph{Block-table batch operations}: adding, dropping, reordering, and duplicating rows edit per-row block tables, rather than indexing, padding, and concatenating the cached arrays.
\item \emph{Shared prefixes}: rows forked from a common prefix share its blocks through reference counts. Only the partially filled last block is copied on a row's first write (i.e., copy-on-write), rather than each row receiving its own copy of the prefix.
\item \emph{Paged attention kernel}: decode attention is computed by a custom two-pass Metal kernel. It reads each row's tokens through its block table, accumulates a partial softmax per partition, and merges the partitions. SAND instead used MLX's masked scaled dot-product attention over the padded batch.
\item \emph{Bounded prompt prefill}: prompts are prefilled in sub-batches of at most 2{,}048 padded token slots, each copied into the pool and freed before the next, rather than as one left-padded batch.
\item \emph{Chunked re-admission}: a row beyond this bound (e.g., a paused row re-admitted with its generated tokens) is prefilled directly into its own blocks, 512 tokens per forward pass, rather than through the padded prefill.
\item \emph{Length ordering}: questions are admitted in order of decreasing prompt length, rather than by identifier.
\end{enumerate}

\section{Experimental Setup}
\label{sec:setup}

\paragraph{Models and data.}
Qwen3-1.7B~\citep{yang2025qwen3} (28 decoder layers, hidden size 2048) was run in bf16.
Six further models are assessed in Table~\ref{tab:othermodels}.
The GSM8K~\citep{cobbe2021gsm8k} training and test pools contain \NFitPool{} and \NTestPool{} questions, respectively.
In both modes, the model was prompted to reason step by step and to box its final answer.
GSM8K answers were scored by the last boxed value of the visible answer, never the reasoning trace.
MATH-500~\citep{lightman2023verify} answers were scored on the last boxed answer by the \texttt{is\_equiv} checker of \citet{hendrycks2021math}, which compares normalized answer strings.

\paragraph{Token caps.}
A generation which hits its cap counts as wrong.
On GSM8K, all compared rows of all three models were capped at \CapMatched{} generated tokens.
On MATH-500, thinking-off was capped at \MhCapOff{} and thinking-on at \MhCapOn{} tokens.
The Qwen3.5 gap checks (Tables~\ref{tab:othermodels} and~\ref{tab:q35gap}) used a cap of \OmtFiveTwoCap{} tokens, for both modes of Qwen3.5-2B and for thinking-on of Qwen3.5-0.8B.

\paragraph{Sampling.}
Qwen3-1.7B and Qwen3-0.6B were sampled with temperature \OffTemp, top-$p$ \OffTopP, and top-$k$ \OffTopK{} for thinking-off, and with temperature \OnTemp, top-$p$ \OnTopP, and top-$k$ \OnTopK{} for thinking-on.
MiniCPM5-1B was sampled with temperature \McOffTemp{} for thinking-off and \McOnTemp{} for thinking-on, with top-$p$ \McTopP{} and no top-$k$ filtering.
No min-$p$ filtering or repetition or presence penalty was applied, and the generation seed was \GenSeed.
Qwen3.5-2B instead used its model card's sampling, i.e., temperature \OmFiveTemp{} and a presence penalty of \OmtFiveTwoPenOn{} for thinking-on and \OmtFiveTwoPenOff{} for thinking-off.
Each model kept its sampling settings on MATH-500.
One generation was assessed per question and method.

\paragraph{Relative strength.}
State norms vary by more than an order of magnitude across layers, so a fixed $\alpha$ is not comparable between layers.
Strength is thus set relative to the mean state norm.
For relative strength $s$, the applied displacement is
\begin{equation}
\|\alpha v\| = s \cdot \overline{\|h^{L}\|}, \qquad \text{i.e.,} \quad \alpha = s\, \overline{\|h^{L}\|} / \|v\|,
\label{eq:strength}
\end{equation}
where $\overline{\|h^{L}\|}$ is the mean thinking-off state norm at layer $L$ over the fit questions.
We refer to $\alpha = 1$ as the \emph{raw} vector.

\paragraph{Statistics.}
Differences between methods were calculated per question.
95\% percentile intervals were computed by a paired bootstrap over questions with \NBoot{} resamples, and are listed in the tables.
A difference is called significant if its interval excludes zero, and within noise otherwise.
These intervals are not corrected for multiple comparisons.

\paragraph{SAND decoding.}
Each row was sampled with its own keyed random stream, so that its tokens do not depend on the other rows in its batch (up to bf16 batch-shape numerics).
On each split, the thinking-off, nudged, and thinking-on rows were decoded to completion in lockstep batches of up to \MaxRows{} rows.
Token and step counts were then derived from these stored rows by Equation~\ref{eq:casc}.
Agreement was checked on the extracted answer strings.
All experiments were run with MLX on an Apple M2 Pro with 16GB of memory.

\section{WSP Instances and Fitting Frameworks}
\label{app:wsp}

\subsection{Fitting Frameworks}
\label{sec:frameworks}

A constant vector such as $\bar{d}^{L}$ requires only the two states at the answer-start token.
A fitted edit (i.e., an LP or ridge weight edit, or a learned direction) further requires position labels: where thinking-off should produce a different token, and where it should be left alone.
The two modes write different answers, so their positions do not align.
We align them by forcing one mode's answer through the other, in one of two ways.

\paragraph{Notation.}
For a question $q$, let $y_{\mathrm{on}}(q)$ be thinking-on's visible answer, i.e., the tokens after the closing tag of its reasoning trace, and let $y_{\mathrm{off}}(q)$ be thinking-off's own answer.
For an answer $y = (y_{1}, \dots, y_{n})$ and $t \in \{0, \dots, n-1\}$, let $p_{\mathrm{off}}(\cdot \mid q, y_{1:t})$ and $p_{\mathrm{on}}(\cdot \mid q, y_{1:t})$ be the next-token distributions of the unedited model given $x_{\mathrm{off}}(q) \oplus y_{1:t}$ and $x_{\mathrm{on}}(q) \oplus y_{1:t}$, respectively, where $\oplus$ denotes concatenation.
Let $h^{L}_{t}(q; y)$ be the layer-$L$ state at the last token of $x_{\mathrm{off}}(q) \oplus y_{1:t}$.
Position $t$ thus predicts $y_{t+1}$, and $t = 0$ is the answer-start token, i.e., $h^{L}_{0}(q; y) = \hoff(q)$.
For tokens $a$ and $b$, let $m_{t}(a, b) = \log p_{\mathrm{off}}(a \mid q, y_{1:t}) - \log p_{\mathrm{off}}(b \mid q, y_{1:t})$ be the thinking-off margin of $a$ over $b$.
In both frameworks, answers are cut at \FwTfMaxAnswer{} tokens, and a position at which either compared token is a template or control token is not labeled.

\paragraph{Teacher forcing.}
Under teacher forcing, the forced answer is thinking-on's, $y = y_{\mathrm{on}}(q)$.
The labels come from thinking-off's top token $\hat{y}_{t} = \arg\max_{a} p_{\mathrm{off}}(a \mid q, y_{1:t})$:
\begin{equation}
\mathcal{C} = \{ (q, t) : \hat{y}_{t} \neq y_{t+1} \}, \qquad \mathcal{A} = \{ (q, t) : \hat{y}_{t} = y_{t+1} \}.
\label{eq:tfsets}
\end{equation}
We refer to $\mathcal{C}$ as the \emph{change} positions and to $\mathcal{A}$ as the \emph{leave-alone} positions.
At a change position, the target token is $y_{t+1}$, and the target margin $m_{t}(y_{t+1}, \hat{y}_{t})$ is negative before the edit.
At a leave-alone position, the margin of $\hat{y}_{t}$ over thinking-off's second token is to be preserved.
Thinking-on's states at the same positions are obtained by a second forward pass.

On the fit split, the \FwTfItems{} questions whose reasoning trace closed yield \FwTfPos{} labeled positions, of which \FwTfChange{} (\FwTfChangeRate\%) are change positions.
Per question, up to \FwTfMaxPer{} change positions and as many leave-alone positions (at least \FwTfMinLeave{} and at most \FwTfMaxPer) are sampled, giving \FwTfSelChange{} change and \FwTfSelLeave{} leave-alone positions.
The learned vectors use the same rule, with answers cut at 256 tokens.

Teacher forcing requires only a single forward pass per question, without generation, and each change position is labeled by the token thinking-on generated.
However, teacher forcing carries two drawbacks.
First, most change positions differ in wording or formatting rather than numerical content: at \FwTfNoDigit\% of the fit change positions, neither compared token contains a digit, and at \FwTfWsPunct\%, the two
tokens differ only in whitespace, case, or punctuation.
At \FwTfNoDigit\% of the fit change positions, neither token contains a digit, and at \FwTfWsPunct\%, the two tokens differ only in whitespace, case, or punctuation.
Second, the fit and its use are mismatched.
An edit is fit on states which follow thinking-on's answer prefix, yet at inference, the edited model conditions on its own tokens.
This mismatch is known as exposure bias~\citep{bengio2015scheduled,ranzato2015sequence}.

\paragraph{On-policy fitting.}
Under on-policy fitting, the forced answer is thinking-off's own, $y = y_{\mathrm{off}}(q)$, sampled at a cap of \FwOpCap{} tokens (answers which hit the cap or loop are dropped).
The labels now come from thinking-on, which reads the same answer prefix after its own reasoning trace.
Let $\tilde{y}_{t} = \arg\max_{a} p_{\mathrm{on}}(a \mid q, y_{1:t})$ be thinking-on's top token, and let $\kappa = \FwOpTau$.
Then
\begin{equation}
\mathcal{F} = \{ (q, t) : \tilde{y}_{t} \neq y_{t+1}, \;\; p_{\mathrm{on}}(\tilde{y}_{t} \mid q, y_{1:t}) \geq \kappa \}, \qquad \mathcal{A}' = \{ (q, t) : \tilde{y}_{t} = y_{t+1} \},
\label{eq:opsets}
\end{equation}
where $\mathcal{F}$ are the \emph{fork} positions and $\mathcal{A}'$ are the leave-alone positions.
At a fork, the target token is $\tilde{y}_{t}$ and the target margin is $m_{t}(\tilde{y}_{t}, y_{t+1})$.
At a leave-alone position, the margin of $y_{t+1}$ over thinking-off's best other token is to be preserved.

Each answer keeps only its positions up to and including its \FwOpK-th fork (with at most \FwTfMaxPer{} leave-alone positions), since thinking-off's answer has left the edited path beyond them.
On the fit split, \FwOpItems{} answers yield \FwOpPos{} positions, of which \FwOpFork{} (\FwOpForkRate\%) are forks and \FwOpAgree{} are leave-alone positions; \FwOpKeptFork{} forks and \FwOpKeptAgree{} leave-alone positions are kept.

On-policy fitting removes the mismatch of teacher forcing.
Its states are those thinking-off visits when decoding its own answer, and thinking-on labels them, as in DAgger~\citep{ross2011dagger}.
However, it requires a second generation pass, and its labels are noisier, since thinking-on continues an answer it did not write.
Furthermore, its answers are those of the unedited model.
Once an edit changes a token, later states again differ from the fitted ones, and refitting on the edited model's answers was not run.

\paragraph{Targets.}
Table~\ref{tab:frameworks} maps each row family to its framework, target, and site.
A \emph{displacement} target asks for a fixed shift along a given direction at change positions (Equation~\ref{eq:lp}).
A \emph{token} target is a cross-entropy term towards the target token at change positions, with a KL term to the unedited model at leave-alone positions.
A \emph{margin} target asks for a gain of the target margin, linearized through the final norm and unembedding or through the Jacobian lens.
A \emph{state} target asks for thinking-on's state at the same position.
Methods marked ``neither'' use no position labels.
Unless stated otherwise, edits are applied at the answer-start token and every generated token.

\subsection{Weight-Space Programming Instances Evaluated}
\label{sec:methods}

The WSP instances are grouped as in Table~\ref{tab:steer}.
All target the same contrast (thinking-on versus thinking-off), use the same splits, and are chosen by the selection gate.
All are scripted constructions and solvers; agentic LLM-editor search~\citep{skianis2026wsp} was not evaluated.

\paragraph{Constant vectors.}
Following CAA~\citep{panickssery2023caa}, the DiffMean vector of Equation~\ref{eq:dim} is the mean thinking shift $\bar{d}^{L}$ over the fit questions, added at the last prompt token and every generated token.
DiffMean is also applied at the last layer over change positions, and at the layer selected by a pre-fitted Jacobian lens~\citep{gurnee2026workspace}.
Finally, a unit direction is learned by gradient descent, as in refusal direction optimization~\citep{wollschlager2025geometry}, with a cross-entropy term on change positions and a KL term on leave-alone positions.

\paragraph{Answer-start and fading positions.}
\citet{skianis2026wsp} showed that in-context learning may be written into a model through the shift examples cause at the final prompt token.
We thus also apply Equation~\ref{eq:steer} at the answer-start token only.
A fading window weights the vector by $\omega(k) = \max(0, 1 - k/D)$ at generated offset $k$, for a window of $D$ tokens.
A position-weighted variant instead weights each offset by its teacher-forced disagreement rate.

\paragraph{Multi-layer and learned vectors.}
Vectors are combined across layers, either the three best single layers or three equidistant layers (9, 18, and 27).
Their strengths are set by scaling, by coordinate ascent on validation accuracy, or by coordinate ascent on a teacher-forced score.
Per-layer directions and strengths are also learned by backpropagation through the frozen model.

\paragraph{LP weight edits.}
\citet{barry2026wslp} showed that a sparse rank-one weight edit may be found by linear programming.
For a fixed direction $u$ and MLP activations $a(t)$, the edit $W \leftarrow W + u\, w^{\top}$ adds $(a(t)^{\top} w)\, u$ at position $t$, and $w$ solves
\begin{equation}
\min_{w, \xi, \zeta \geq 0} \; \|w\|_{1} + C \Big( \sum_{t} \xi_{t} + \sum_{t'} \zeta_{t'} \Big) \quad \text{s.t.} \quad a(t)^{\top} w + \xi_{t} \geq \delta, \quad |a(t')^{\top} w| \leq \epsilon + \zeta_{t'},
\label{eq:lp}
\end{equation}
where $t$ and $t'$ range over change and leave-alone positions, $\xi$ and $\zeta$ are slack variables with penalty $C$, $\delta$ is the required margin, and $\epsilon$ is the tolerance.

Two kinds of constraint rows are used.
In \emph{displacement} LPs, the rows are the activations themselves.
$\delta$ is then the shift along $u$ required at change positions (one tenth of the mean state norm, rescaled to the applied strength), and $\epsilon$ bounds the shift at leave-alone positions.
In \emph{J-lens-linearized} LPs, each row is $c(t)\, a(t)$, where $c(t)$ is the change of the target margin per unit shift along $u$, linearized through the Jacobian lens~\citep{gurnee2026workspace}.
These constraints are on token margins, with $\delta \in \{1, 2, 4\}$ nats, and are verified by a forward pass and re-solved if the realized change disagrees.
The displacement LP is evaluated, sparse and prefiltered, at the last layer and inside the layer and strength search.
The J-lens-linearized LP is evaluated at the three layers ranked highest by the lens; its joint on-policy variant concatenates rows over several layers.

\paragraph{Ridge edits.}
Following MEMIT~\citep{meng2022memit}, multi-parameter edits are solved in closed form.
With $n_{c}$ keys $K_{c}$ at change positions, target displacements $R$, and $n_{a}$ protected keys $K_{a}$ at leave-alone positions, the edit $\Delta W$ satisfies
\begin{equation}
\Delta W\, (S_{c} + \lambda S_{a} + \gamma \bar{s} I) = B,
\label{eq:ridge}
\end{equation}
where $S_{c} = K_{c} K_{c}^{\top} / n_{c}$ and $S_{a} = K_{a} K_{a}^{\top} / n_{a}$ are the per-key second moments, $B = R K_{c}^{\top} / n_{c}$, $\bar{s}$ is the mean diagonal of $S_{c} + \lambda S_{a}$, and $\lambda$ and $\gamma$ weight the protected keys and the ridge penalty.
The last layer, layers 7 through 19 (with MEMIT's residual spreading), and all 28 layers are edited, with either MLP or residual keys.

\paragraph{On-policy fits and attention edits.}
Ridge and LP edits are refit on the on-policy data, with fork positions in place of change positions.
The LP edit is also moved to the attention output and value projections.
Finally, the best fitted edits are re-applied at the answer-start token only.

\section{Selection Details}
\label{app:selection}

\paragraph{Selection gate.}
For each method, the validation rows are thinking-off and the method's grid (or its screened finalists).
A row is eligible if its mean generated tokens are at most \TokRatioMax{} times thinking-off's, and its loop and cap-hit rates do not exceed thinking-off's.
The best eligible row (by accuracy, then fewer tokens) is selected only if it strictly beats thinking-off.
Otherwise, the method's test result is thinking-off.
Each selected configuration was evaluated once on the test split.
The decoding variants of Table~\ref{tab:sand} run more than one row per question by design, so the token criterion is reported for them but not applied.

\paragraph{Constant vectors.}
The DiffMean vector at every generated position was searched over layers 7, 11, 15, and 19 and strengths raw, 0.025, 0.05, 0.1, and 0.2; layer \DimGenLayer{} at strength \DimGenStrength{} was selected.
The answer-start variant was searched over layers 7, 11, and 15 and the same strengths, plus 0.4.
The fading ($D \in \{20, 50\}$) and position-weighted variants were searched over the two best answer-start layers (11 and 15), each at its best strength and the next lower one, where one exists.
The top-3 multi-layer variants combine layers 7, 11, and 15, with strength 0.4 included.

\paragraph{Fitted edits.}
LP and ridge edits, the last-layer DiffMean, and the learned direction were first screened without generation.
Their score is the rate of change positions flipped to thinking-on's token, minus the rate of leave-alone positions disturbed.
On-policy fits were scored on the on-policy validation positions, with forks as change positions.
The learned vectors and the coordinate ascent on the teacher-forced score were instead scored by the mean log-probability of thinking-on's answer, forced under the thinking-off prompt.
Finalists were then generated on the validation split and chosen by the selection gate.
Edits re-applied at the answer-start token were scaled by 1 to 32 (last-layer edits) or 1 to 8 (multi-layer edits).

\paragraph{Naive DiffMean and thinking nudge.}
Both vectors were searched over layers 11, 15, and 19 and strengths 0.2, 0.4, and raw.
$\vhard$ requires only the thinking shifts, and thus uses all \NHard{} hard fit questions.
$\vfull$ and the numerical check of Theorem~\ref{thm:split} (maximum absolute error below \IdentityErr) also require thinking-off states, which are cached for \NStates{} of the \NFit{} fit questions.
They thus use \NEasy{} easy and \NHardUsed{} hard questions, weighted \WEasyUsed\% and \WHardUsed\%.
For each model, SAND's nudge was selected under two protocols, both on the validation split alone.
The \emph{nudge pick} is the nudge chosen alone by the selection gate.
The \emph{SAND pick} is the nudge whose SAND row has the highest validation accuracy, among those whose SAND row strictly beats the plain second sample.
For Qwen3-1.7B, both protocols select the raw $\vhard$ at layer \NudgeLayer.

\section{Additional Tables}
\label{app:grids}

\begin{table*}[!htbp]
\centering\small\setlength{\tabcolsep}{4pt}
\caption{The Thinking Gap of Hybrid Models on GSM8K, With 95\% Intervals: Columns are as in Table~\ref{tab:othermodels}, and the last column is the gap's 95\% paired bootstrap interval. The Astra edit~\citep{takehi2026weightspace} is applied to thinking-on only (Table~\ref{tab:q35gap}).}
\label{tab:othermodelsci}
\begin{tabular}{lrrrcrrl}
\toprule
& \multicolumn{2}{c}{Test Acc} & & & & & \\
\cmidrule(lr){2-3}
Model & Off & On & Gap & Significant gap & Cap hits & Closed & 95\% CI \\
\midrule
Qwen3-1.7B (reference) & \OffTest & \OnTest & $+\GapTest$ & \textcolor{green!60!black}{\checkmark} & \OnCapRate & 99.7 & [$\GapTestLo$, $\GapTestHi$] \\
\midrule
Qwen3-0.6B & \SixOffTest & \SixOnTest & $+\SixGapTest$ & \textcolor{green!60!black}{\checkmark} & \SixOnCapTest & \OmtSixClosed & [$\SixGapTestLo$, $\SixGapTestHi$] \\
MiniCPM5-1B & \OmtMcOneOff & \OmtMcOneOn & $\OmtMcOneGap$ & \textcolor{green!60!black}{\checkmark} & \OmtMcOneOnCap & \OmtMcOneClosed & [$\OmtMcOneLo$, $\OmtMcOneHi$] \\
MiniCPM5-2B & \OmtMcTwoOff & \OmtMcTwoOn & $\OmtMcTwoGap$ & \textcolor{red}{$\times$} & \OmtMcTwoOnCap & \OmtMcTwoClosed & [$\OmtMcTwoLo$, $\OmtMcTwoHi$] \\
Qwen3.5-2B & \OmtFiveTwoOff & \OmtFiveTwoOn & $\OmtFiveTwoGap$ & \textcolor{red}{$\times$} & \OmtFiveTwoOnCap & \OmtFiveTwoClosed & [$\OmtFiveTwoLo$, $\OmtFiveTwoHi$] \\
Gemma-4-E2B & 90.0 & 90.3 & $+0.3$ & \textcolor{red}{$\times$} & 0.0 & 100.0 & [$-1.7$, $+2.7$] \\
\midrule
Qwen3.5-0.8B & 56.0 & 15.7 & $-40.3$ & \textcolor{red}{$\times$} & 83.3 & 16.7 & [$-46.3$, $-34.3$] \\
Qwen3.5-0.8B (Astra edit) & 56.0 & 69.0 & $+13.0$ & \textcolor{green!60!black}{\checkmark} & 2.7 & 95.0 & [$+7.0$, $+19.3$] \\
\bottomrule
\end{tabular}
\end{table*}

\begin{table*}[p]
\centering\small
\caption{All Evaluated Scripted WSP Instances on GSM8K (Qwen3-1.7B): Columns and row labels are as in Table~\ref{tab:steer}. For rows marked $^{a}$, no configuration passed the selection gate, so none was tested (the method defaults to thinking-off); ``Val Acc'' is that of the best finalist.}
\label{tab:steerfull}
\renewcommand{\arraystretch}{0.9}\begin{adjustbox}{max width=\linewidth, max totalheight=0.9\textheight}
\begin{tabular}{@{}lcccc@{}}
\toprule
Method & Val Acc & Test Acc & Tokens ($\times$ off) & $\Delta$ [95\% CI] \\
\midrule
Thinking-off & 83.3 & 83.0 & 1.00 & -- \\
Thinking-on (cap 8{,}192) & 92.7 & 90.7 & 7.09 & $+7.7$ [$+3.7$, $+11.7$] \\
\midrule
\multicolumn{5}{@{}l}{\textbf{Steering vectors}} \\
\multicolumn{5}{@{}l}{\quad\emph{Single-layer DiffMeans}} \\
\qquad DiffMean, layer $\times$ strength search & 86.7 & 84.0 & 0.91 & $+1.0$ [$-2.7$, $+4.7$] \\
\qquad DiffMean, answer-start token only & 87.3 & 81.7 & 0.93 & $-1.3$ [$-5.0$, $+2.0$] \\
\qquad DiffMean, fading window & 88.7 & 84.0 & 0.93 & $+1.0$ [$-2.0$, $+4.0$] \\
\qquad DiffMean, position-weighted & 84.7 & 82.7 & 0.93 & $-0.3$ [$-4.0$, $+3.3$] \\
\qquad DiffMean over change positions, last layer & 86.0 & 83.0 & 0.92 & $+0.0$ [$-4.3$, $+4.0$] \\
\qquad DiffMean at the J-lens-selected layer & 86.7 & 83.3 & 0.92 & $+0.3$ [$-4.0$, $+4.7$] \\
\qquad Naive DiffMean $v_{\mathrm{naive}}$ (Equation~\ref{eq:vfull}), answer-start token only & 86.7 & 80.3 & \textbf{0.87} & $-2.7$ [$-7.0$, $+1.3$] \\
\qquad Thinking nudge $v_{\mathrm{nudge}}$ (Equation~\ref{eq:vhard}), answer-start token only & 88.0 & 83.7 & 0.95 & $+0.7$ [$-2.7$, $+4.0$] \\
\multicolumn{5}{@{}l}{\quad\emph{Directions learned by gradient descent}} \\
\qquad Learned direction, last layer & 84.0 & 84.0 & 1.01 & $+1.0$ [$-2.7$, $+4.7$] \\
\qquad Learned per-layer directions, three best layers & 87.3 & 83.3 & 0.94 & $+0.3$ [$-4.0$, $+4.7$] \\
\qquad Learned per-layer directions, layers 9/18/27 & 90.0 & 83.3 & 1.04 & $+0.3$ [$-4.0$, $+4.7$] \\
\multicolumn{5}{@{}l}{\quad\emph{Multiple layers steered jointly}} \\
\qquad Three best layers, each at $1/3$ strength & 85.3 & 81.3 & 0.91 & $-1.7$ [$-5.3$, $+2.0$] \\
\qquad Three best layers, strengths by coordinate ascent on validation accuracy & 89.3 & 82.0 & 0.93 & $-1.0$ [$-4.7$, $+2.7$] \\
\qquad Layers 9/18/27, strengths by coordinate ascent on validation accuracy & 90.7 & 82.3 & 0.93 & $-0.7$ [$-4.3$, $+3.0$] \\
\qquad Three best layers, strengths by coordinate ascent on a teacher-forced score & 88.7 & 82.0 & 0.94 & $-1.0$ [$-4.7$, $+2.7$] \\
\midrule
\multicolumn{5}{@{}l}{\textbf{Weight edits}} \\
\multicolumn{5}{@{}l}{\quad\emph{Rank-one LP edits of an MLP output matrix}} \\
\qquad LP edit, last layer (prefiltered) & 88.7 & 83.3 & 0.92 & $+0.3$ [$-3.3$, $+4.0$] \\
\qquad LP edit, last layer (sparse, $k{=}8$) & 88.0 & \textbf{85.0} & 0.94 & $\mathbf{+2.0}$ [$-1.7$, $+5.7$] \\
\qquad LP edit, last layer (sparse), answer-start token only & 90.0 & 82.3 & 0.88 & $-0.7$ [$-4.7$, $+3.3$] \\
\qquad LP edit, layer $\times$ strength search (prefiltered) & 88.7 & 80.0 & 0.92 & $-3.0$ [$-6.7$, $+0.7$] \\
\qquad LP edit, layer $\times$ strength search (sparse) & 85.3 & 80.3 & 1.06 & $-2.7$ [$-6.3$, $+1.0$] \\
\qquad J-lens-linearized LP edit (dense) & 88.7 & 84.3 & 0.93 & $+1.3$ [$-2.3$, $+5.0$] \\
\qquad J-lens-linearized LP edit (sparse) & 86.0 & 82.7 & 0.99 & $-0.3$ [$-4.3$, $+3.7$] \\
\qquad Joint J-lens-linearized LP edit, 12 layers in 10--24, on-policy & 84.0 & 83.7 & 1.16 & $+0.7$ [$-3.0$, $+4.7$] \\
\qquad Joint J-lens-linearized LP edit, 12 layers in 10--24$^{a}$ & 82.0 & -- & -- & -- \\
\qquad Joint J-lens-linearized LP edit, layers 22--24, on-policy & 85.3 & 83.3 & 0.89 & $+0.3$ [$-4.0$, $+4.7$] \\
\qquad Joint J-lens-linearized LP edit, layers 22--24 & 85.3 & 82.0 & 0.95 & $-1.0$ [$-5.0$, $+3.0$] \\
\qquad Joint J-lens-linearized LP edit, on-policy, answer-start token only & 87.3 & 84.3 & 1.03 & $+1.3$ [$-2.3$, $+5.0$] \\
\multicolumn{5}{@{}l}{\quad\emph{Ridge-regression edits}} \\
\qquad Ridge edit, last layer, MLP keys & 86.7 & 82.7 & 0.94 & $-0.3$ [$-3.7$, $+3.0$] \\
\qquad Ridge edit, last layer, residual keys & 86.7 & 84.7 & 0.93 & $+1.7$ [$-2.0$, $+5.3$] \\
\qquad Ridge edit, last layer, residual keys, answer-start token only & 88.7 & 82.0 & 0.94 & $-1.0$ [$-5.0$, $+3.0$] \\
\qquad Ridge edit, last layer, on-policy & 86.7 & 83.7 & 0.94 & $+0.7$ [$-3.3$, $+4.3$] \\
\qquad Ridge edit, last layer, settings matched to the on-policy fit & 84.7 & 81.7 & 0.94 & $-1.3$ [$-5.0$, $+2.3$] \\
\qquad Ridge edit, last layer, on-policy, answer-start token only & 88.0 & 83.0 & 1.01 & $+0.0$ [$-4.0$, $+3.7$] \\
\qquad Ridge edit, layers 7/11/15/19, MLP keys & 89.3 & 79.0 & 0.99 & $-4.0$ [$-8.0$, $-0.3$] \\
\qquad Ridge edit, layers 7/11/15/19, residual keys & 88.7 & 84.0 & 1.00 & $+1.0$ [$-2.7$, $+4.7$] \\
\qquad Ridge edit, all 28 layers, MLP$^{a}$ & 78.0 & -- & -- & -- \\
\qquad Ridge edit, all 28 layers, MLP and attention output$^{a}$ & 88.0 & -- & -- & -- \\
\qquad Ridge edit, all 28 layers, residual keys$^{a}$ & 81.3 & -- & -- & -- \\
\multicolumn{5}{@{}l}{\quad\emph{LP edits at attention sites}} \\
\qquad Joint J-lens-linearized LP edit, attention output projection, on-policy & 85.3 & 83.3 & 0.95 & $+0.3$ [$-3.7$, $+4.3$] \\
\qquad Joint J-lens-linearized LP edit, attention output projection & 86.7 & 82.3 & 0.98 & $-0.7$ [$-4.7$, $+3.3$] \\
\qquad Joint J-lens-linearized LP edit, attention value projection, on-policy$^{a}$ & 0.0 & -- & -- & -- \\
\qquad Joint J-lens-linearized LP edit, attention value projection$^{a}$ & 58.7 & -- & -- & -- \\
\bottomrule
\end{tabular}\end{adjustbox}
\end{table*}

\begin{table*}[!htbp]
\centering\small\setlength{\tabcolsep}{4pt}
\caption{The Thinking Gap of Qwen3.5-0.8B on GSM8K, Without and With the Astra Edit: Columns are as in Table~\ref{tab:othermodels}. The Astra edit~\citep{takehi2026weightspace} is applied to thinking-on only, so both rows share base thinking-off. Due to the model's long reasoning traces, the thinking-on token cap was raised to 32,768.}
\label{tab:q35gap}
\begin{tabular}{lrrrcrr}
\toprule
& \multicolumn{2}{c}{Test Acc} & & & & \\
\cmidrule(lr){2-3}
Model & Off & On & Gap & Significant gap & Cap hits & Closed \\
\midrule
Qwen3.5-0.8B & 56.0 & 15.7 & $-40.3$ & \textcolor{red}{$\times$} & 83.3 & 16.7 \\
Qwen3.5-0.8B (Astra edit) & 56.0 & 69.0 & $+13.0$ & \textcolor{green!60!black}{\checkmark} & 2.7 & 95.0 \\
\bottomrule
\end{tabular}
\end{table*}

\end{document}